\documentclass[10pt,twocolumn,letterpaper]{article}

\usepackage[pagenumbers]{cvpr}
\usepackage{booktabs}
\usepackage{multirow}
\usepackage{graphicx}
\usepackage{colortbl}
\usepackage{tabularx,listings,needspace}

\usepackage{microtype}

\definecolor{cvprblue}{rgb}{0.21,0.49,0.74}
\definecolor{lightblue}{RGB}{221,235,247}
\definecolor{gray90}{gray}{0.90}
\definecolor{darkgreen}{RGB}{34,139,34}
\definecolor{darkred}{RGB}{190,50,50}
\usepackage[breaklinks,colorlinks,allcolors=cvprblue]{hyperref}
\hypersetup{
  pdftitle={Fit-o3: Spatio-Temporally Grounded Action Quality Assessment in Fitness Videos},
  pdfauthor={Ruxiang Duan, Yi Sun, Xiaoye Liang, Yiming Huang, Yiheng Zhu, Shikun Feng}
}

\newcommand{\paperTitle}{Fit-o3: Spatio-Temporally Grounded\\Action Quality Assessment in Fitness Videos}
\title{%
  \raisebox{\dimexpr .5ex-.5\height\relax}{%
    \includegraphics[height=11mm,trim=188bp 43bp 188bp 72bp,clip]{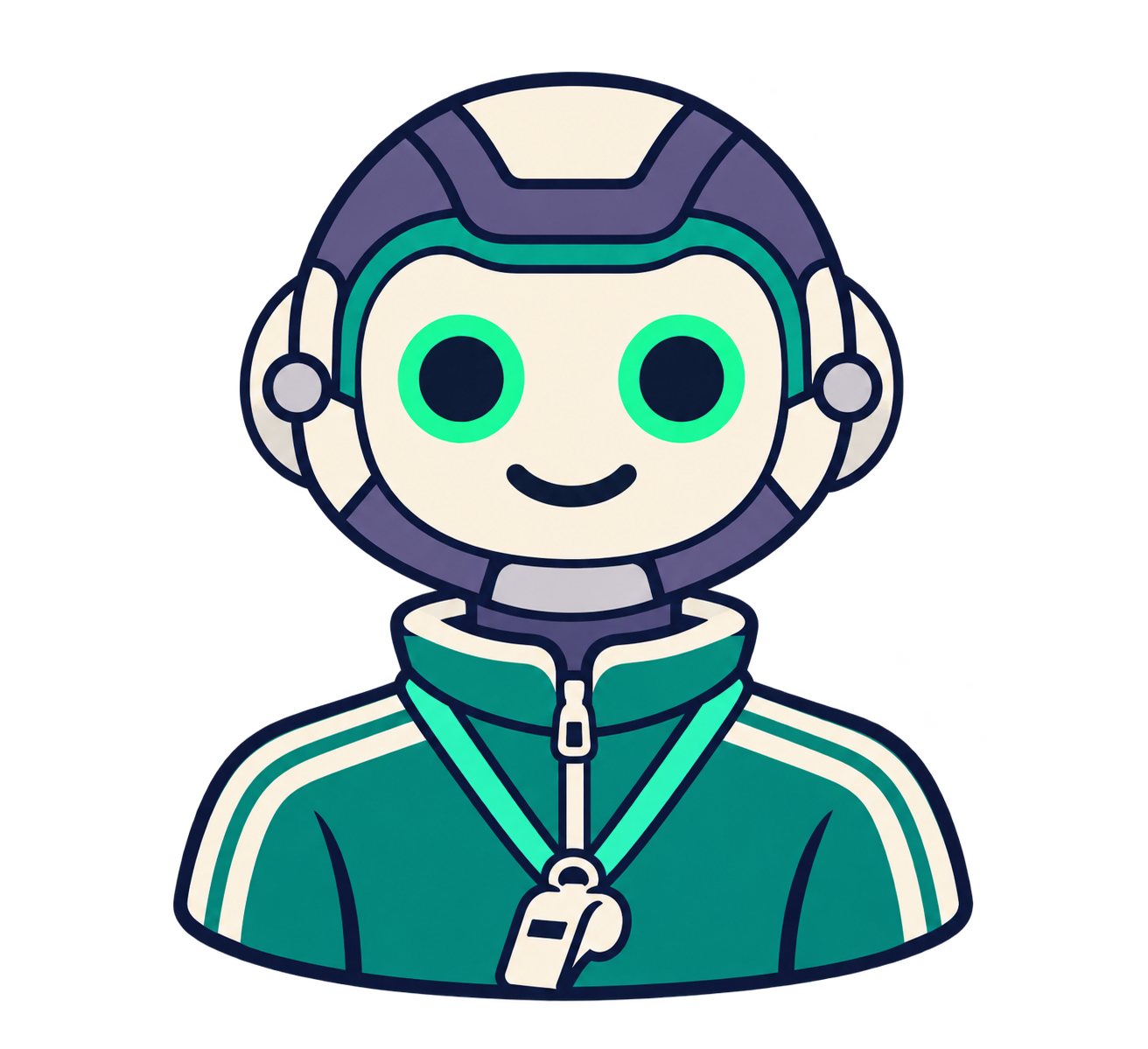}}%
  \hspace{.7em}%
  \begin{tabular}{@{}c@{}}\paperTitle\end{tabular}%
}
\renewcommand{\thetitle}{\paperTitle}

\author{%
  Ruxiang Duan\textsuperscript{3,*}\enspace
  Yi Sun\textsuperscript{1,4,*}\enspace
  Xiaoye Liang\textsuperscript{1,5}\enspace
  Yiming Huang\textsuperscript{1,6}\enspace
  Yiheng Zhu\textsuperscript{1,2,\textdagger}\enspace
  Shikun Feng\textsuperscript{1,2,\textdagger}\\[5pt]
  \normalsize \textsuperscript{1}Zhongguancun Academy\quad
  \textsuperscript{2}Zhongguancun Institute of Artificial Intelligence\\
  \normalsize \textsuperscript{3}South China University of Technology\quad
  \textsuperscript{4}Institute of Automation, Chinese Academy of Sciences\\
  \normalsize \textsuperscript{5}Beihang University\quad
  \textsuperscript{6}Nankai University\\[4pt]
  \small \textsuperscript{*}Equal contribution.\quad
  \textsuperscript{\textdagger}Corresponding authors.\\
  \small \href{mailto:zhuyiheng@zgci.ac.cn}{\nolinkurl{zhuyiheng@zgci.ac.cn}}\quad
  \href{mailto:fengshikun@zgci.ac.cn}{\nolinkurl{fengshikun@zgci.ac.cn}}%
}

\begin{document}
\maketitle
\begin{abstract}
Execution errors in fitness videos often involve subtle deviations in posture or joint coordination at specific phases of a movement.
Existing action quality assessment (AQA) methods mainly provide holistic scores or textual feedback, with limited visual evidence of when and where errors occur.
Linking corrections to this evidence helps learners review the affected movement and make targeted adjustments on their next attempt.
Conventional video grounding uses a language query to specify the event to localize.
We therefore introduce Spatio-Temporal Grounded Action Quality Assessment (STG-AQA), which requires a model to identify execution errors from video, ground each error in time and on the body, and provide an overall quality judgment and a correction for each error.
To support this task, we construct the STG-AQA benchmark from EgoExo-Fitness and the Qualcomm Exercise Video Dataset (QEVD), aligning error descriptions, temporal intervals, body-region boxes, and corrective feedback under a common evaluation protocol.
For this task, we propose Fit-o3, a vision-language model (VLM) that presents visual evidence for each reported error before issuing an overall judgment and recommending how to correct each error.
We teach this assessment structure through supervised fine-tuning (SFT) and refine the model with group relative policy optimization (GRPO) using a Grounded Assessment Reward (GAR) defined over pass/fail accuracy, temporal error localization, body-region localization, and report format.
Fit-o3 surpasses all evaluated open-source baselines in joint spatio-temporal error localization and on two of the three corrective feedback metrics.
\end{abstract}

\section{Introduction}
\label{sec:intro}

\begin{figure}[t]
    \centering
    \includegraphics[width=0.90\columnwidth]{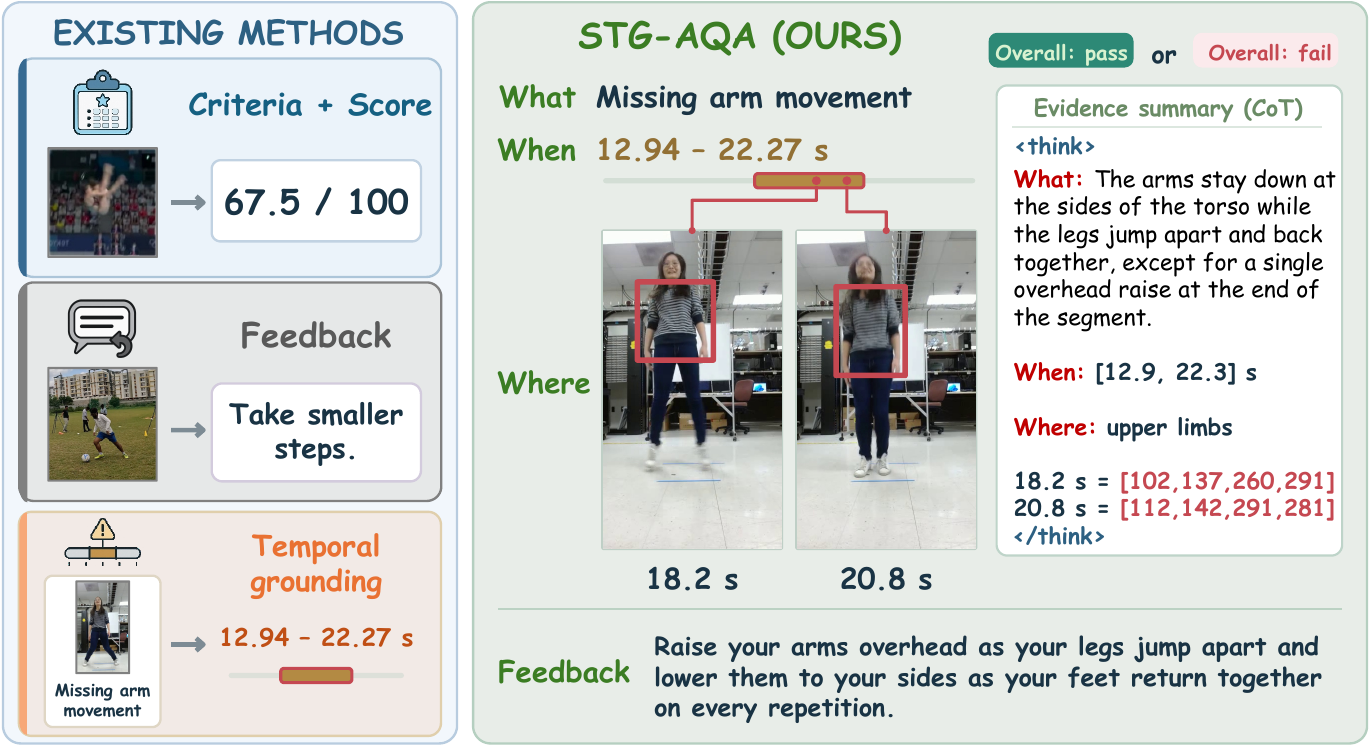}
    \caption{
        \textbf{Assessment tasks and outputs in prior work and STG-AQA.}
        Existing tasks include quality scoring, classification, textual feedback, and temporal grounding of a specified error.
        STG-AQA (right) reports \textit{what} went wrong, \textit{when} it occurred, and \textit{where} it appears on the body, along with an overall quality judgment and a correction for each error.
    }
    \label{fig:teaser}
\end{figure}

AQA uses video to evaluate how well a person performs an action, with applications in sports analysis, skill learning, and fitness coaching~\cite{yin2026decade}.
In fitness exercises, deviations in posture or joint coordination may appear only at particular phases of a movement.
Feedback that identifies an error and shows when it occurs and which body part is involved helps learners review the affected movement and make a targeted correction on their next attempt.
In the jumping jack example on the right of \cref{fig:teaser}, the assessment identifies the repetitions in which the learner's arms stay at their sides and advises raising them overhead as the feet move apart.

Common AQA formulations predict quality scores through regression or score distribution modeling, or classify whether an action achieves its intended goal (\cref{sec:related-aqa}).
FineDiving~\cite{xu2022finediving} adds procedure annotations and temporal alignment, and FineParser~\cite{xu2024fineparser} uses human foreground masks to supervise spatio-temporal parsing.
Language-based methods generate professional commentary or technical explanations, and ExpertAF~\cite{ashutosh2025expertaf} provides coaching feedback and corrective demonstrations.
FitAQA~\cite{zheng2026fitaqa} evaluates error perception, correctness judgment, and temporal grounding. Its grounding questions specify the error to localize.
Video grounding and reasoning-based segmentation similarly use an explicit or implicit language query to guide target selection (\cref{sec:related-stvg}).
Dibenedetto et al.~\cite{dibenedetto2025aispotme} detect and temporally localize exercise errors, including categories defined by the body part involved. We study how to associate each detected error with its time intervals, frame-level body-region boxes, and a correction in a single assessment.

We introduce \textbf{STG-AQA} to bring error discovery, evidence localization, and correction into a single assessment, as illustrated in \cref{fig:teaser}.
Given an exercise clip and action information, the model judges the overall execution quality and describes the errors it detects.
It links each reported error to one or more time intervals, body-region boxes on sampled frames, and a corresponding correction.
This structure lets a reader check which part of the video supports a diagnosis and which deviation the advice addresses.

We construct the \textbf{STG-AQA benchmark} from EgoExo-Fitness~\cite{li2024egoexofitness} and QEVD~\cite{panchal2024qevd}, retaining available error descriptions and timing annotations from FitAQA for the QEVD clips.
The benchmark contains $876$ clips ($355$ from EgoExo-Fitness and $521$ from QEVD) across $24$ dataset-specific exercise categories, including $432$ clips labeled \texttt{pass}.
It provides $1{,}271$ temporal annotation records and $17{,}144$ body-region box annotations and links them to error descriptions and corrective feedback where available.

We propose \textbf{Fit-o3}, a VLM that presents evidence for each error before giving an overall quality judgment and corresponding corrections.
We teach this assessment structure through SFT and refine the model with GRPO~\cite{shao2024deepseekmath}.
Fit-o3 achieves a mean video intersection over union (mVIoU) of $27.85$ on EgoExo-Fitness and $12.35$ on QEVD.

Our contributions are threefold:
\begin{itemize}
    \item We introduce \textbf{STG-AQA}, to our knowledge the first fitness AQA task to require models to discover execution errors in a video, ground each error with time intervals and frame-level body-region boxes, and provide an overall judgment and error-specific corrections in a single response.
    \item We build the \textbf{STG-AQA benchmark} by augmenting EgoExo-Fitness and QEVD with body-region boxes derived from the joints involved in each error and checked against red, green, and blue (RGB) frames. We align the available descriptions, time intervals, boxes, and reference corrections by error, enabling evaluation of joint localization and corrective feedback under one protocol.
    \item We propose \textbf{Fit-o3}, which combines SFT on assessments that link errors and corrections to visual evidence with reinforcement learning guided by \textbf{GAR}. GAR scores judgment accuracy, temporal and spatial localization, and output format together. Fit-o3 surpasses all evaluated open-source baselines on both test sets in joint spatio-temporal error localization and on two of the three reference-based corrective feedback metrics (\cref{tab:main-stg-aqa}).
\end{itemize}

\section{Related Work}
\label{sec:related}

\subsection{Action Quality Assessment}
\label{sec:related-aqa}

AQA has expanded from scoring and ranking performances to generating feedback on action execution.
Early work predicted judges' scores from pose features and explored pose corrections as feedback~\cite{pirsiavash2014assessing}.
Learned video features support score regression in sports~\cite{parmar2017olympic,xu2020fisscore}, and pairwise ranking estimates relative skill~\cite{doughty2018ranking}.
Other formulations include score distributions~\cite{tang2020usdl}, contrastive score regression~\cite{yu2021core}, classification of whether an action achieves its goal~\cite{parmar2022winfail}, and scoring based on performance grades~\cite{xu2022likert}.
FineDiving aligns annotated action steps, and FineParser combines foreground supervision with temporal correspondences to capture local execution details.
MTL-AQA~\cite{parmar2019mtl} adds commentary generation to action recognition and score prediction.
Ego-Exo4D~\cite{grauman2024egoexo4d} pairs videos of skilled activities with expert commentary, and Narrative Action Evaluation~\cite{zhang2024nae} studies generation of professional assessments in natural language.
ExpertAF~\cite{ashutosh2025expertaf} generates coaching feedback and offers corrected demonstrations through expert video retrieval and pose generation, while TechCoach~\cite{li2026techcoach} models technical points to predict scores and descriptive commentary.
CPR-Coach~\cite{wang2024cprcoach} annotates single and composite errors, LucidAction~\cite{dong2024lucidaction} includes deductions annotated by experts, and FLEX~\cite{yin2025flex} links exercise steps, errors, and feedback.
Fitness-AQA~\cite{parmar2022fitnessaqa} provides expert annotations of common form errors in three strength exercises.
AIFit~\cite{fieraru2021aifit} compares reconstructed three-dimensional (3D) motion with correct demonstrations and grounds corrective feedback in the affected repetitions and joints.
BioCoach~\cite{ji2026biocoach} combines video and 3D skeletal kinematics to generate feedback aligned with exercise phases.
CoT-AFA~\cite{qi2026cotafa} annotates step-level form errors and corrective suggestions and adds chain-of-thought (CoT) explanations~\cite{wei2022chainofthought}.
STG-AQA jointly evaluates error identification, the associated time interval and body-region boxes, and explanatory feedback.

\subsection{Spatio-Temporal Video Grounding}
\label{sec:related-stvg}

TALL~\cite{gao2017tall} localizes the video interval described by a sentence, and VidSTG~\cite{zhang2020vidstg} extends language-guided localization to a sequence of bounding boxes for the referred target.
TubeDETR~\cite{yang2022tubedetr}, STCAT~\cite{jin2022stcat}, and CG-STVG~\cite{gu2024cgstvg} use video--text encoding, shared templates, and visual context refinement, respectively, to localize targets in time and space.
STPro~\cite{garg2025stpro} studies weak supervision, VISA~\cite{yan2024visa} segments video objects from implicit queries, and SARL-STG~\cite{gao2026sarlstg} uses reinforcement learning to refine spatio-temporal predictions.
Veason-R1~\cite{gong2026veason} uses CoT initialization and GRPO for video reasoning segmentation, while Open-o3-Video~\cite{meng2026openo3} trains video question answering with rewards for answer accuracy and spatio-temporal evidence.
In standard spatio-temporal video grounding, a language query specifies the target, and the model predicts its time interval and a sequence of bounding boxes.
In STG-AQA, the model predicts what went wrong in the action video as part of the assessment.
For each reported error, it provides a time interval, bounding boxes for the affected body regions, and explanatory feedback grounded in the video evidence.

\section{Task and Benchmark}
\label{sec:task-benchmark}

\begin{figure*}[t]
    \centering
    \includegraphics[width=0.9\textwidth]{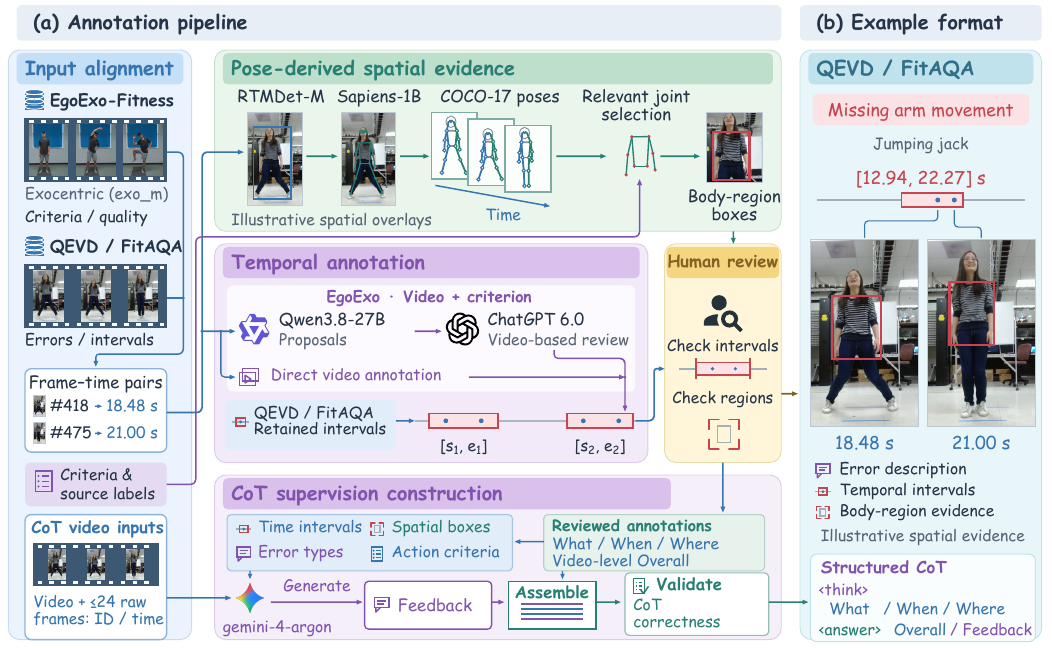}
    \caption{
    \textbf{STG-AQA annotation and CoT supervision.}
    \textbf{(a) Annotation pipeline.}
    We align videos, criteria, source labels, and frame--time mappings
    for EgoExo-Fitness (\texttt{exo\_m}) and QEVD/FitAQA.
    We annotate EgoExo-Fitness intervals from video, with optional VLM
    assistance, and retain FitAQA intervals for QEVD. We derive body-region
    boxes from error-related pose joints using RTMDet-M~\cite{lyu2022rtmdet} and
    Sapiens-1B~\cite{khirodkar2024sapiens}.
    After human review of intervals and boxes,
    Gemini 4 Argon~\cite{deepmind2026gemini4argon} generates
    \textit{Feedback} from the video and reference annotations. We
    assemble validated feedback with \textit{What}, fixed
    \textit{When}/\textit{Where}, and source \textit{Overall} judgments
    into structured reports.
    \textbf{(b) Example report.}
    The report for jumping-jack clip \texttt{0012\_01} links
    \textit{missing arm movement} in $[12.94,22.27]$\,s to illustrative
    body-region boxes at $18.48$\,s and $21.00$\,s.
    }
    \label{fig:annotation_pipeline}
\end{figure*}

\subsection{Task Formulation}
\label{sec:task_formulation}

We define the input $x$, assessment $y$, and each reported error $e_k$ as
\begin{equation}
\begin{aligned}
    x &= (V,a,d,L,\mathcal A),\\
    y &= (\mathcal E,q,f), \qquad \mathcal E=(e_1,\ldots,e_K),\\
    e_k &= (w_k,\mathcal I_k,\mathcal B_k),
\end{aligned}
\label{eq:stgaqa_report}
\end{equation}
where $V$ is the video clip of duration $L$ seconds, $a$ is the exercise
name, and $d$ contains optional technique notes. Each public anchor in
$\mathcal A=\{(j,I_j,t_j)\}_{j\in\mathcal J}$ pairs an indexed RGB
image $I_j$ with its clip-relative timestamp $t_j$. Anchors are selected
independently of the reference errors and their locations. The input
supplies no clip-specific reference error descriptions or localizations.

The assessment contains $K$ errors, an overall judgment $q$
(\texttt{pass}, \texttt{fail}, or \texttt{uncertain} for insufficient
evidence), and feedback $f$. Error identifiers link the text description
$w_k$ (\emph{What}), intervals $\mathcal I_k$ (\emph{When}), and evidence
boxes $\mathcal B_k$ (\emph{Where}) to the corresponding correction $f_k$
in a \texttt{fail} report. For \texttt{pass}, $K=0$ and $f$ is a no-error
summary. A superscript $\star$ denotes a reference field.

Intervals $[s,e]\in\mathcal I_k$ use clip-relative seconds and
satisfy $0\leq s<e\leq L$. Errors may recur or overlap in time.
Each $(j,b)\in\mathcal B_k$ gives an evidence box on an anchor within
one of these intervals, up to timestamp rounding. Multiple boxes may
share an anchor. Coordinates $b=(b_1,b_2,b_3,b_4)$ give the left, top,
right, and bottom on a $0$--$1000$ grid of the displayed image, with
$b_1<b_3$ and $b_2<b_4$.

\subsection{Benchmark Construction}
\label{sec:benchmark-construction}

The annotation pipeline is shown in \cref{fig:annotation_pipeline}.

\paragraph{Data sources.}
For EgoExo-Fitness, we use the
front-facing exocentric view (\texttt{exo\_m}) and retain
the source action standards, quality judgments, and comments.
For QEVD, we consolidate clips from
the COACH, Benchmark, and Competition subsets, inheriting
error descriptions and temporal annotations from
FitAQA~\cite{zheng2026fitaqa}.
Additional clips from QEVD-FIT-300k provide quality-assessment
samples.
Source criteria are retained as annotation guidance and
provenance, while each error is represented by its description
and associated evidence.

\paragraph{Temporal annotation.}
For EgoExo-Fitness, action standards and available correct
demonstrations guide the identification of execution
deviations and relevant motion phases.
Depending on the action, intervals are proposed by a local
Qwen3.8-27B model~\cite{qwenteam2026qwen38} and visually reviewed, or
annotated directly with an interactive multimodal assistant.
Disputed boundaries are inspected in native frames.
For QEVD, we retain the FitAQA intervals and recover their
correspondence to the clips using crop offsets and actual
frame rates.
All intervals use clip-relative timestamps with native-frame
mappings; repeated occurrences, sustained errors, and local
core-evidence spans are recorded distinctly.

\paragraph{Spatial evidence.}
We detect performers with RTMDet-M~\cite{lyu2022rtmdet} and estimate poses
using Sapiens-1B~\cite{khirodkar2024sapiens}, mapping the poses to the Common Objects in Context
(COCO) 17-keypoint layout~\cite{coco2017keypoints}.
Error-related joints define padded body-region boxes after
cross-frame person association, confidence filtering, and
geometric checks, followed by RGB verification.
Each box is linked to its error description, temporal
interval, and native frame.
Pose estimates assist localization, while action standards
and RGB evidence support the error judgment.
For sideways QEVD clips identified through visual inspection,
input frames and box targets are rotated together by
$90^\circ$ clockwise.
Original media and annotations are preserved, as are frame
identities and timestamps.

\paragraph{Structured report construction.}
For each failed clip, Gemini 4 Argon~\cite{deepmind2026gemini4argon}
uses the video, evidence frames, guidelines, and source annotations
to write each error description and a correction. We attach the annotated
time intervals and boxes to each description, use the source clip label
for the overall judgment, and pair each restated error with its correction.
Passing clips use a fixed no-error template. Clips with unknown labels
retain their available annotations.

\paragraph{Quality control.}
Three fitness enthusiasts jointly conducted a manual review of all
samples, including any model-generated annotations.
They first checked the overall judgments and reported errors against
the RGB footage and excluded judgments with insufficient visual evidence.
For supported errors, they then verified the association between each
error and its time intervals, corrected inaccurate boundaries, and
adjusted boxes that were misaligned with the affected body regions. Finally,
they checked the model-generated feedback against the verified errors
and exercise guidelines, revising suggestions that did not address the
observed deviation or conflicted with the guidelines.

\subsection{Dataset Statistics and Splits}
\label{sec:benchmark-statistics}

\paragraph{Dataset composition.}
The clips come from $480$ source recording groups and cover $24$
exercise categories ($12$ per dataset). They span $3.95$ hours
(mean $16.22$,s, range $2.60$--$47.03$,s).
\cref{tab:benchmark_statistics} summarizes annotations and splits.

\begin{table}[t]
    \centering
    \caption{
        \textbf{STG-AQA dataset statistics and splits.}
        \textit{Missing} denotes unavailable clip-level quality
        labels, rather than a separate quality class.
        Intervals and boxes count annotation records;
        multiple error-related boxes may share a frame.
    }
    \label{tab:benchmark_statistics}
    \small
    \setlength{\tabcolsep}{5pt}
    \resizebox{\columnwidth}{!}{%
    \begin{tabular}{lrrrrrrrrr}
        \toprule
        & \multicolumn{4}{c}{Clip-level quality}
        & \multicolumn{2}{c}{Localization annotations}
        & \multicolumn{3}{c}{Data split} \\
        \cmidrule(lr){2-5}
        \cmidrule(lr){6-7}
        \cmidrule(lr){8-10}
        Dataset
        & Total & Pass & Fail & Missing
        & Intervals & Boxes
        & Train & Val. & Test \\
        \midrule
        EgoExo-Fitness
        & 355 & 165 & 151 & 39
        & 745 & 3,170
        & 213 & 72 & 70 \\
        QEVD
        & 521 & 267 & 252 & 2
        & 526 & 13,974
        & 313 & 103 & 105 \\
        \midrule
        \textbf{Total}
        & \textbf{876}
        & \textbf{432}
        & \textbf{403}
        & \textbf{41}
        & \textbf{1,271}
        & \textbf{17,144}
        & \textbf{526}
        & \textbf{175}
        & \textbf{175} \\
        \bottomrule
    \end{tabular}%
    }
\end{table}

\paragraph{Annotation coverage.}
Boxes span $14{,}644$ distinct frames across clips. We exclude $38$
local core-evidence spans from full-boundary evaluation. There are $821$
complete reports ($389$ error reports and $432$ no-error templates),
and $55$ clips retain partial annotations. Even complete reports may
cover only some of the errors in a clip.

\paragraph{Data splits.}
We partition deduplicated clips by source recording group into train,
validation, and test splits (approximately $3{:}1{:}1$), accounting for
dataset, exercise, and label proportions. All splits cover all $24$
categories. Subject-level separation has not been established.
Optional class balancing applies only to training. The splits contain
$66$, $12$, and $8$ orientation-corrected QEVD clips, respectively.

\paragraph{Evaluation protocol.}
We use the validation split for model selection and the test split for
final evaluation. Judgment metrics use the $168$ labeled test clips.
For each localization or feedback metric, reference coverage defines a
fixed test subset across methods.

\section{Method}
\label{sec:method}

\begin{figure*}[t]
    \centering
    \includegraphics[width=0.9\textwidth]{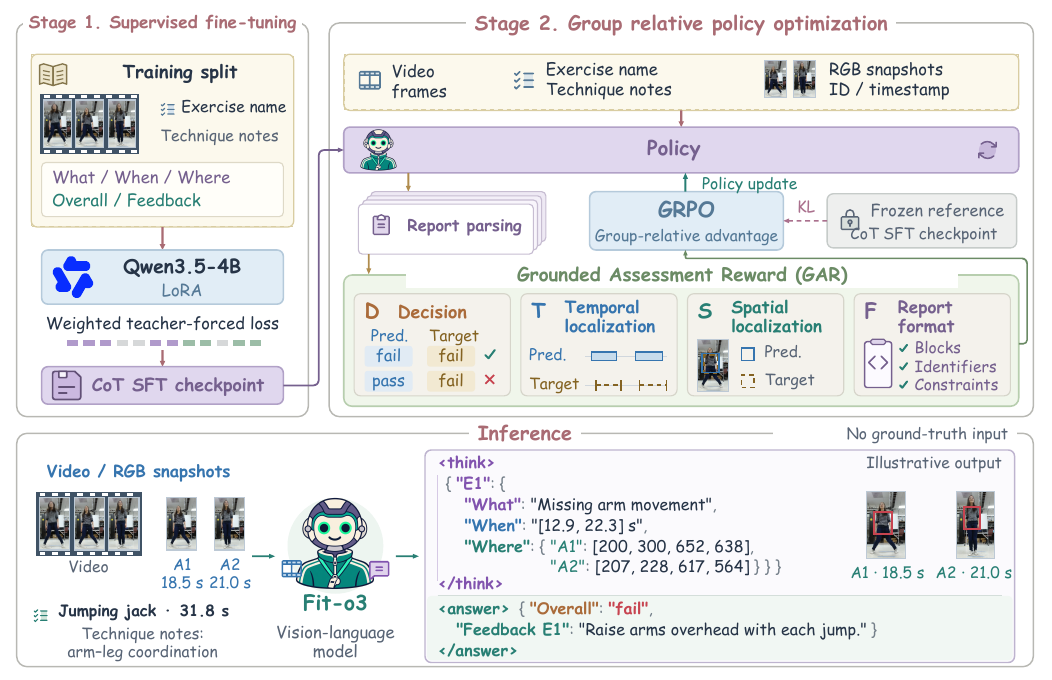}
    \caption{
    \textbf{Training and inference of Fit-o3.}
    SFT learns from grounded reports, and GRPO refines the model with GAR.
    At inference, Fit-o3 links each reported error to visual evidence and
    gives an overall judgment and corrective feedback.
    }
    \label{fig:training_framework}
\end{figure*}

Given $x$ from \cref{sec:task_formulation}, Fit-o3 generates a report
sequence $z$ that places error evidence before the overall judgment and
corrective feedback (\cref{fig:training_framework}).

\paragraph{Stage 1. SFT.}
\label{sec:method-sft}
We adapt Qwen3.5-4B~\cite{qwenteam2026qwen35} with low-rank
adaptation (LoRA)~\cite{hu2022lora} on the grounded CoT reports from
\cref{sec:benchmark-construction}. Let $z^\star$ serialize $y^\star$ and
let $\mathcal P_h$ index the target tokens for supervision term $h$.
We supervise the full report and give extra weight to the first evidence
token (error presence), judgment, and feedback:
\begin{equation}
    \begin{aligned}
        \ell_h &= -\frac{1}{|\mathcal P_h|}
            \sum_{n\in\mathcal P_h}
            \log \pi_\theta(z^\star_n\mid x,z^\star_{<n}),\\
        \mathcal L_{\mathrm{SFT}}(x,z^\star)
            &= u_x \sum_{h:\,\mathcal P_h\ne\varnothing}
                  \lambda_h\ell_h.
    \end{aligned}
    \label{eq:fit-o3-sft-loss}
\end{equation}
where $\lambda_h$ is the weight of supervision term $h$ and $u_x$ is the
sample weight.

\paragraph{Stage 2. Reinforcement learning with GAR.}
\label{sec:method-grpo}
We initialize the trainable policy and frozen reference
$\pi_{\mathrm{ref}}$ from the SFT checkpoint. For each input $x$, the
rollout policy $\pi_{\mathrm{old}}$ samples $G=4$ candidate reports.

\paragraph{GAR.}
\label{sec:method-reward}
GAR scores each report through four components.

\noindent\textbf{Spatial reward $r_S$.}
Let $B_j$ and $B_j^\star$ be the valid predicted and reference box sets
at anchor $j$, $\mathcal J^\star$ the anchors with reference boxes, and
$m_{\mathrm{IoU}}$ the maximum summed intersection over union (IoU)
under one-to-one box matching. We include optional box proximity $p_S$:
\begin{equation}
    \begin{aligned}
        s_S &= \frac{1}{|\mathcal J^\star|}
              \sum_{j\in\mathcal J^\star}
              \frac{m_{\mathrm{IoU}}(B_j^\star,B_j)}{|B_j^\star|},\\
        r_S &= (1-\alpha)s_S+\alpha p_S.
    \end{aligned}
    \label{eq:fit-o3-spatial-reward}
\end{equation}

\noindent\textbf{Temporal reward $r_T$.}
Let $U$ and $U^\star$ be the unions of valid predicted and reference
error intervals, respectively, and $p_T$ the optional endpoint proximity:
\begin{equation}
    \begin{aligned}
        s_T &= \frac{|U\cap U^\star|}{|U\cup U^\star|},\\
        r_T &= (1-\alpha)s_T+\alpha p_T.
    \end{aligned}
    \label{eq:fit-o3-temporal-reward}
\end{equation}

\noindent\textbf{Format reward $r_F$.}
A report receives one if it satisfies the output schema and zero
otherwise. The check covers the evidence and answer blocks, links between
errors and feedback, and constraints on reported times and boxes.

\noindent\textbf{Decision accuracy reward $r_D$.}
On clips with a reference judgment, a report receives one if its
completed answer block contains a single \texttt{pass} or \texttt{fail}
label that matches the reference. Otherwise, it receives zero.

The optional proximity terms distinguish near misses when IoU is zero.
For a predicted interval $[s,e]$ and box $b$, let the starred quantities
denote their references. We define the pairwise similarities as
\begin{equation}
    \begin{aligned}
        \kappa_T &= \exp\!\left(-\frac{|s-s^\star|+|e-e^\star|}
                                      {2\max(d_{\min},e^\star-s^\star)}\right),\\
        \kappa_S &= \exp\!\left(-\frac{1}{4}\sum_{c=1}^4
                              \frac{|b_c-b_c^\star|}{\eta_c}\right).
    \end{aligned}
    \label{eq:fit-o3-proximity}
\end{equation}
where $d_{\min}$ is a duration floor and
$\eta=(w^\star,h^\star,w^\star,h^\star)$ contains the reference box width
and height. For both proximity terms, we maximize the sum of pairwise
similarities under one-to-one matching and divide by the size of the
larger set. We compute $p_T$ over merged intervals and average the
frame-level scores over $\mathcal J^\star$ to obtain $p_S$. The
coefficient $\alpha$ controls the contribution of proximity.

Let $\mathcal H$ contain the components with defined scores and
positive weights. GAR is their weighted mean.
\begin{equation}
    R_{\mathrm{GAR}}(x,z,y^\star)=\frac{\sum_{h\in\mathcal H}\omega_h r_h}
                  {\sum_{h\in\mathcal H}\omega_h}.
    \label{eq:fit-o3-total-reward}
\end{equation}

\paragraph{GRPO update.}
We use outcome-supervised GRPO~\cite{shao2024deepseekmath}, with the
GAR score of each report providing its reward:
\begin{equation}
    R_i = R_{\mathrm{GAR}}(x,z_i,y^\star),\qquad
    A_i = \frac{R_i-\bar R}{\max(\sigma_R,\tau)}.
    \label{eq:fit-o3-group-advantage}
\end{equation}
Here $\bar R$ and $\sigma_R$ are the group mean and population standard
deviation of rewards. We set $A_i=0$ when $\sigma_R\leq 10^{-8}$.
The normalization floor $\tau$ is $0$ for EgoExo-Fitness and $0.035$
for QEVD. We share $A_i$ across report tokens and average token losses
within each report. We use a clip radius of $0.2$, a Kullback--Leibler
(KL) penalty to the frozen reference, and one policy update per rollout
batch. On QEVD, we detach pre-update token probabilities for the
rollout term in the policy ratio.

\section{Experiments}
\label{sec:experiments}

\begin{table*}[t]
    \centering
    \caption{\textbf{Main STG-AQA results.} Within each dataset, \textbf{bold} and \underline{underline} mark the highest and second-highest distinct scores among open-source baselines and Fit-o3 variants. Commercial endpoints provide an additional comparison. Higher is better on all metrics. Acc. and BAcc. denote accuracy and balanced accuracy, BS denotes BERTScore F1, and R-L denotes ROUGE-L.}
    \label{tab:main-stg-aqa}
    \small
    \setlength{\tabcolsep}{4.5pt}
    \renewcommand{\arraystretch}{1.00}
    \begin{tabular}{@{}ll*{10}{r}@{}}
    \toprule
    & & \multicolumn{3}{c}{\textbf{Overall judgment}}
      & \multicolumn{4}{c}{\textbf{Error description and localization}}
      & \multicolumn{3}{c}{\textbf{Corrective feedback}} \\
    \cmidrule(lr){3-5}\cmidrule(lr){6-9}\cmidrule(l){10-12}
    \textbf{Group} & \textbf{Model} & Acc. & BAcc. & F1 & What BS & mTIoU & mIoU & mVIoU
          & METEOR & R-L & BS \\
    \midrule
    \multicolumn{12}{@{}l}{\textbf{EgoExo-Fitness}} \\
    \addlinespace[1pt]
    \textsc{Commercial} & Gemini 4 Argon & 76.19 & 75.81 & 81.01 & 71.97 & 70.12 & 6.46 & 5.45 & 17.46 & 13.91 & 86.95 \\
     & GPT-6.1 Sol & 82.54 & 82.66 & 81.36 & 61.02 & 58.20 & 7.04 & 8.89 & 12.20 & 9.65 & 87.09 \\
    \midrule[0.25pt]
    \textit{Open-source} & Qwen3.5-4B & 52.38 & 53.13 & 11.76 & 3.03 & 5.77 & 1.70 & 0.00 & 7.19 & 5.06 & \textbf{88.78} \\
     & Open-o3-Video-7B & 50.79 & 50.00 & 67.37 & \textbf{77.84} & 12.91 & 0.00 & 0.00 & 11.06 & 11.40 & 87.24 \\
     & CTVG-4B & 41.27 & 40.68 & 57.47 & 66.58 & 2.33 & 0.00 & 0.00 & 9.32 & 9.15 & 87.68 \\
     & TimeLens2-4B & 50.79 & 51.06 & 41.51 & 32.85 & 0.00 & 0.00 & 0.00 & 7.99 & 6.92 & 88.35 \\
     & TimeLens2-8B & 61.90 & 62.25 & 52.00 & 33.57 & 2.34 & 0.00 & 0.00 & 8.58 & 7.26 & \underline{88.39} \\
    \midrule[0.25pt]
    \textcolor{cvprblue!55!black}{\textbf{Fit-o3 (ours)}} & CoT SFT & \underline{80.95} & \underline{80.90} & \underline{81.82} & \underline{74.42} & \underline{59.61} & \underline{15.19} & \underline{13.67} & \underline{17.38} & \underline{16.59} & 87.69 \\
     & CoT SFT + GRPO & \textbf{84.13} & \textbf{84.02} & \textbf{85.29} & 69.90 & \textbf{66.09} & \textbf{29.18} & \textbf{27.85} & \textbf{17.83} & \textbf{16.66} & 87.50 \\
    \midrule
    \multicolumn{12}{@{}l}{\textbf{QEVD}} \\
    \addlinespace[1pt]
    \textsc{Commercial} & Gemini 4 Argon & 80.00 & 80.15 & 82.64 & 76.36 & 60.84 & 13.08 & 8.58 & 17.05 & 14.88 & 86.46 \\
     & GPT-6.1 Sol & 80.95 & 81.04 & 83.93 & 64.58 & 47.47 & 16.25 & 13.51 & 13.05 & 14.22 & 86.30 \\
    \midrule[0.25pt]
    \textit{Open-source} & Qwen3.5-2B & 49.52 & 50.00 & 66.24 & \underline{67.65} & 6.79 & 0.00 & 0.00 & 6.38 & 9.89 & \underline{86.69} \\
     & Qwen3.5-4B & 46.67 & 47.01 & 60.56 & 54.90 & \underline{26.29} & 2.65 & 0.91 & 11.03 & 13.71 & 84.76 \\
     & Qwen3.5-9B & 49.52 & 49.71 & 57.60 & 47.16 & 13.11 & 1.37 & 0.50 & 6.28 & 7.45 & 86.25 \\
     & Open-o3-Video-7B & 49.52 & 50.00 & 66.24 & 67.54 & 6.72 & 0.00 & 0.00 & 5.96 & 8.63 & 86.49 \\
     & CTVG-4B & 48.57 & 49.04 & 65.38 & 65.81 & 0.00 & 0.00 & 0.00 & 4.80 & 6.97 & 85.84 \\
     & TimeLens2-4B & 17.14 & 17.16 & 18.69 & 14.67 & 1.01 & 0.00 & 0.00 & 2.52 & 4.60 & \textbf{87.00} \\
     & TimeLens2-8B & \underline{60.00} & \underline{60.34} & \underline{70.42} & 64.14 & 0.30 & 0.00 & 0.00 & 5.86 & 8.62 & 86.49 \\
    \midrule[0.25pt]
    \textcolor{cvprblue!55!black}{\textbf{Fit-o3 (ours)}} & CoT SFT & \textbf{98.10} & \textbf{98.08} & \textbf{98.04} & 64.68 & 22.61 & \underline{10.70} & \underline{7.08} & \underline{13.39} & \underline{15.00} & 86.09 \\
     & CoT SFT + GRPO & \textbf{98.10} & \textbf{98.08} & \textbf{98.04} & \textbf{69.00} & \textbf{38.41} & \textbf{22.84} & \textbf{12.35} & \textbf{15.15} & \textbf{15.57} & 86.21 \\
    \bottomrule
    \end{tabular}
\end{table*}

\subsection{Experimental Setup}
\label{sec:experimental-setup}

\paragraph{Datasets.}
We evaluate on the held-out EgoExo-Fitness and QEVD splits of our benchmark. Our test split from EgoExo-Fitness contains 70 exercise clips, including 31 pass and 32 fail clips with known overall labels. Our test split from QEVD contains 105 clips, with 53 pass and 52 fail labels. We use the orientation-corrected QEVD clips and transform the associated reference boxes to the corrected image coordinates.

\paragraph{Baselines.}
We compare Fit-o3 with commercial models (Gemini 4 Argon and GPT-6.1 Sol~\cite{openai2026gpt61sol}) and open-source baselines. The open-source group covers Qwen3.5, Open-o3-Video, and the temporal grounding models Confidence-based Temporal Video Grounding (CTVG)~\cite{chen2026ctvg} and TimeLens2~\cite{zhu2026timelens2}. Each model is asked to return an overall judgment, error descriptions, time intervals, spatial evidence, and corrective feedback in one response given the exercise and its video. We evaluate the CTVG-4B generator under this prompt with confidence-based selection disabled. Within each dataset we use a fixed test set, a common assessment instruction, and the same RGB evidence anchors. Visual encoding is model-dependent. Local baselines use sampled video and the supplied anchors, Gemini receives a video preview and anchors, and GPT receives timestamped images including the anchors. On QEVD, the local baselines target 3 frames per second (fps) while the adapted model uses its native grid at up to 8 fps. We compare the systems under these input settings.

\paragraph{Implementation.}
We adapt Qwen3.5-4B separately for each dataset. For GRPO with GAR, we use AdamW~\cite{loshchilov2019adamw} with a learning rate of $8\times 10^{-6}$ and one pass over 183 EgoExo-Fitness or 311 QEVD training clips, giving 23 and 78 updates, respectively. The frozen-reference KL weights are $0.05$ and $0.06$. On QEVD, we report the epoch-3 SFT checkpoint and the GRPO checkpoint trained with GAR at step 78, selected within that run on validation data. For our models, inference uses greedy decoding with a budget of 1,536 output tokens and stops at the closing answer tag.

\paragraph{Metrics.}
For the \emph{evidence block}, we score \emph{What} by matching predicted
error descriptions one-to-one with the teacher-generated reference
descriptions from \cref{sec:benchmark-construction}, maximizing the sum
of BERTScore F1~\cite{zhang2020bertscore}. We divide by the larger of the
two description counts and average over clips with reference descriptions.
For \emph{When}, we report the mean temporal IoU (mTIoU) between the
unions of predicted and annotated intervals. For \emph{Where}, we
report the mean spatial IoU (mIoU) on annotated RGB anchors. To
evaluate \emph{When} and \emph{Where} jointly, we adapt the video
IoU protocol introduced for VidSTG~\cite{zhang2020vidstg} to the RGB
anchors. We sum spatial IoU
on anchors shared by the predicted and reference time intervals
and divide by the number of anchors in their union. We report
mVIoU by averaging this score over clips with complete reference
boxes at the positive anchors. For the \emph{answer block}, we
score the \emph{Overall} judgment using accuracy, balanced accuracy,
and F1 on clips with known overall labels, with \texttt{fail} as
the positive class for F1. On fail clips with reference feedback, we
score \emph{Feedback} using the Metric for Evaluation of Translation
with Explicit Ordering (METEOR)~\cite{banerjee2005meteor}, the longest
common subsequence variant of Recall-Oriented Understudy for Gisting
Evaluation (ROUGE-L)~\cite{lin2004rouge}, and BERTScore F1.

\subsection{Main Results}
\label{sec:main-results}

\begin{table*}[t]
    \centering
    \caption{\textbf{Answer quality with and without CoT supervision.} \textbf{Bold} and \underline{underline} mark the highest and second-highest results.}
    \label{tab:cot-ablation}
    \small
    \setlength{\tabcolsep}{4.5pt}
    \begin{tabular}{@{}ll*{6}{r}@{}}
    \toprule
    Dataset & SFT variant & Acc. & BAcc. & Fail F1 & METEOR & ROUGE-L & Feedback BS \\
    \midrule
    EgoExo-Fitness & Without CoT & \underline{76.19} & \underline{76.16} & \underline{76.92} & \underline{16.62} & \underline{14.98} & \underline{87.42} \\
     & With CoT & \textbf{80.95} & \textbf{80.90} & \textbf{81.82} & \textbf{17.38} & \textbf{16.59} & \textbf{87.69} \\
    \midrule
    QEVD & Without CoT & \underline{97.14} & \underline{97.12} & \underline{97.03} & \textbf{13.65} & \textbf{15.77} & \underline{84.85} \\
     & With CoT & \textbf{98.10} & \textbf{98.08} & \textbf{98.04} & \underline{13.39} & \underline{15.00} & \textbf{86.09} \\
    \bottomrule
    \end{tabular}
\end{table*}

\begin{table*}[t]
    \centering
    \caption{\textbf{GRPO reward ablation on EgoExo-Fitness and QEVD.} Within each dataset, all GRPO variants start from the same CoT SFT checkpoint. On EgoExo-Fitness, the five-term reference adds a feedback reward to GAR, and the ablations remove terms from this reference. \textbf{Bold} and \underline{underline} mark the highest and second-highest distinct scores within each dataset.}
    \label{tab:reward-ablation}
    \small
    \setlength{\tabcolsep}{4pt}
    \begin{tabular}{@{}l*{8}{r}@{}}
    \toprule
    & \multicolumn{2}{c}{Overall judgment}
    & \multicolumn{3}{c}{Localization}
    & \multicolumn{3}{c}{Corrective feedback} \\
    \cmidrule(lr){2-3}\cmidrule(lr){4-6}\cmidrule(l){7-9}
    Configuration & Acc. & Fail F1 & mTIoU & mIoU & mVIoU
                  & METEOR & R-L & BS \\
    \midrule
    \multicolumn{9}{@{}l}{\textbf{EgoExo-Fitness}} \\
    CoT SFT & \underline{80.95} & \underline{81.82} & 59.61 & 15.19 & 13.67 & \underline{17.38} & \underline{16.59} & 87.69 \\
    \addlinespace[2pt]
    GRPO w/o localization & 77.78 & 76.67 & 54.07 & 0.00 & 0.00 & 16.05 & 15.23 & 87.96 \\
    GRPO w/o spatial & 79.37 & 80.00 & \underline{60.16} & 0.00 & 0.00 & 16.51 & 15.35 & 84.91 \\
    GRPO w/o temporal & 76.19 & 75.41 & 49.96 & \underline{26.23} & 24.57 & 15.99 & 15.32 & \textbf{88.07} \\
    GRPO (five-term reference) & 79.37 & 77.97 & 51.15 & 20.31 & 22.40 & 16.60 & 15.71 & \underline{88.04} \\
    \addlinespace[2pt]
    GRPO w/o decision & 79.37 & 80.00 & 57.49 & 26.08 & \underline{26.91} & 16.69 & 15.89 & 87.77 \\
    GRPO w/o format & 74.60 & 74.19 & 51.74 & 22.03 & 24.07 & 15.66 & 15.12 & 87.94 \\
    GRPO (GAR) & \textbf{84.13} & \textbf{85.29} & \textbf{66.09} & \textbf{29.18} & \textbf{27.85} & \textbf{17.83} & \textbf{16.66} & 87.50 \\
    \midrule
    \multicolumn{9}{@{}l}{\textbf{QEVD}} \\
    CoT SFT & \textbf{98.10} & \textbf{98.04} & 22.61 & 10.70 & 7.08 & 13.39 & 15.00 & 86.09 \\
    \addlinespace[2pt]
    GRPO (decision only) & \underline{97.14} & \underline{97.03} & 19.49 & 9.51 & 6.16 & 13.85 & 15.13 & 84.47 \\
    GRPO (temporal only) & \textbf{98.10} & \textbf{98.04} & 35.23 & \underline{19.29} & 9.94 & 13.96 & \underline{15.36} & 86.03 \\
    GRPO (spatial only) & \textbf{98.10} & \textbf{98.04} & \underline{35.27} & 19.08 & \underline{10.53} & \underline{14.19} & 15.13 & \underline{86.11} \\
    GRPO (GAR) & \textbf{98.10} & \textbf{98.04} & \textbf{38.41} & \textbf{22.84} & \textbf{12.35} & \textbf{15.15} & \textbf{15.57} & \textbf{86.21} \\
    \bottomrule
    \end{tabular}
\end{table*}

\paragraph{Comparison with baselines.}
Table~\ref{tab:main-stg-aqa} shows that both zero-shot commercial
models outperform the open-source baselines on overall judgment and
all three localization metrics on both datasets. Gemini 4 Argon
leads in mTIoU on both datasets, and GPT-6.1 Sol leads in mVIoU on
QEVD. The zero-shot open-source baselines, including Qwen3.5
and temporal grounding models such as CTVG and TimeLens2, score
at most 2.65 on mIoU and below 1.0 on mVIoU across both datasets.
In query-conditioned grounding, the query specifies the target.
STG-AQA is more demanding for zero-shot open-source models
because they must discover deviations from exercise guidelines
in the video before determining when each deviation occurs and
which body regions are involved. A missed error can leave its
reference interval or body region uncovered, and mVIoU credits
box overlap only at anchors shared by the predicted and
reference time intervals.

\paragraph{Fit-o3 performance.}
Under the settings in \cref{sec:experimental-setup}, the CoT SFT
variant of Qwen3.5-4B reaches 80.95\% and 98.10\% accuracy on
EgoExo-Fitness and QEVD, respectively, compared with 52.38\% and
46.67\% for its zero-shot baseline. GRPO with GAR rewards interval
and box alignment separately and improves all three localization
metrics over CoT SFT, raising mVIoU by 14.18 and 5.27 points,
respectively. Across the 20 metric comparisons, Fit-o3 outperforms
all open-source baselines in 17 and ranks first or ties for first
in 12 overall. It achieves the \textbf{highest spatial mIoU on both
datasets} (29.18 on EgoExo-Fitness and 22.84 on QEVD). On
EgoExo-Fitness, its \textbf{joint mVIoU of 27.85 exceeds the best
commercial score of 8.89}.

\subsection{Ablation Study}
\label{sec:diagnostics-and-ablations}

\subsubsection{SFT with and without CoT}
\label{sec:ablation-cot}

Table~\ref{tab:cot-ablation} compares the overall judgment and feedback
of two SFT variants. Grounded CoT SFT generates \emph{What}, \emph{When},
and \emph{Where} before the overall judgment and corrective feedback.
Answer-only SFT produces the judgment and feedback directly.
On both datasets, the CoT variant scores higher on accuracy, balanced
accuracy, Fail F1, and feedback BERTScore. The gains across feedback
metrics are more consistent on EgoExo-Fitness. By describing and locating
each reported deviation before giving the answer, the CoT format provides
explicit observations for the model to refer to when judging the clip and
links each proposed correction to the deviation it addresses.

\subsubsection{Reward Ablation}
\label{sec:ablation-training}

\paragraph{EgoExo-Fitness.}
We first test a five-term objective that includes a feedback reward
alongside the decision, temporal, spatial, and format terms
(Table~\ref{tab:reward-ablation}).
The feedback reward scores corrections
against reference feedback on failed training clips using
ROUGE-L. We remove each term in turn and also remove
both localization terms together. All GRPO variants train for 23 updates
on the same 183 clips and are evaluated on the same 70 test clips.
Removing the spatial reward reduces both spatial and joint IoU to zero.
Removing the feedback reward gives GAR, which raises accuracy from
79.37\% to 84.13\% and joint mVIoU from 22.40 to 27.85 relative to the
five-term reference.

\paragraph{QEVD.}
We then apply the GAR formulation to QEVD. We compare its joint decision,
temporal, and spatial objective with variants that use each reward alone.
All GRPO variants use the same
311 training clips and are evaluated at their validation-selected
checkpoints on the same 105 test clips. Relative to CoT SFT, the
temporal-only reward raises mTIoU from 22.61 to 35.23, and the spatial-only
reward raises mIoU from 10.70 to 19.08. Combining the three rewards in GAR
raises both scores further, to 38.41 and 22.84, and achieves the highest
joint mVIoU of 12.35. GAR also matches the CoT SFT accuracy of 98.10\%
and scores highest on all three feedback metrics in this sweep. These
results suggest that temporal and spatial rewards provide complementary
supervision when combined with the decision reward.

\section{Conclusion}
\label{sec:conclusion}

We introduced STG-AQA to help trainees review their form by linking each execution error to when it occurs, which body region it involves, and how to correct it.
Fit-o3 learns to produce these assessments through SFT on spatio-temporally grounded annotations and reinforcement learning guided by GAR.
On both EgoExo-Fitness and QEVD, it surpasses all evaluated open-source baselines in joint spatio-temporal error localization and on two of the three reference-based corrective feedback metrics.
Precise localization of brief or subtle errors remains a challenge.
Future work should improve localization under varied recording conditions and test whether pose overlays and corrective demonstrations help trainees apply feedback in everyday workouts.

\section*{LLM Usage Statement}
We used OpenAI GPT models to assist with manuscript writing and grammar checks.
The authors led the literature review and developed the research ideas.
For EgoExo-Fitness, Qwen3.8-27B proposed error intervals for some exercises,
and an interactive multimodal assistant helped annotate the others. For
failed clips, Gemini 4 Argon drafted error descriptions and corrective
feedback from the videos, exercise guidelines, and source annotations.
Human reviewers verified and refined the annotations.

{
    \small
    \bibliographystyle{ieeenat_fullname}
    \bibliography{main}

@String(CVPR= {IEEE Conf. Comput. Vis. Pattern Recog.})

@String(ICCV= {Int. Conf. Comput. Vis.})

@String(ECCV= {Eur. Conf. Comput. Vis.})

@String(AAAI = {AAAI})

@String(CVPR  = {CVPR})

@String(ICCV  = {ICCV})

@String(ECCV  = {ECCV})

@inproceedings{pirsiavash2014assessing,
  author = {Pirsiavash, Hamed and Vondrick, Carl and Torralba, Antonio},
  title = {Assessing the Quality of Actions},
  booktitle = {European Conference on Computer Vision (ECCV)},
  pages = {556--571},
  year = {2014},
  doi = {10.1007/978-3-319-10599-4_36},
  url = {https://link.springer.com/chapter/10.1007/978-3-319-10599-4_36}
}

@inproceedings{parmar2019mtl,
  author = {Parmar, Paritosh and Morris, Brendan Tran},
  title = {What and How Well You Performed? A Multitask Learning Approach to Action Quality Assessment},
  booktitle = {Proceedings of the IEEE/CVF Conference on Computer Vision and Pattern Recognition (CVPR)},
  pages = {304--313},
  year = {2019},
  url = {https://openaccess.thecvf.com/content_CVPR_2019/html/Parmar_What_and_How_Well_You_Performed_A_Multitask_Learning_Approach_CVPR_2019_paper.html}
}

@inproceedings{tang2020usdl,
  author = {Tang, Yansong and Ni, Zanlin and Zhou, Jiahuan and Zhang, Danyang and Lu, Jiwen and Wu, Ying and Zhou, Jie},
  title = {Uncertainty-Aware Score Distribution Learning for Action Quality Assessment},
  booktitle = {Proceedings of the IEEE/CVF Conference on Computer Vision and Pattern Recognition (CVPR)},
  pages = {9839--9848},
  year = {2020},
  url = {https://openaccess.thecvf.com/content_CVPR_2020/html/Tang_Uncertainty-Aware_Score_Distribution_Learning_for_Action_Quality_Assessment_CVPR_2020_paper.html}
}

@inproceedings{yu2021core,
  author = {Yu, Xumin and Rao, Yongming and Zhao, Wenliang and Lu, Jiwen and Zhou, Jie},
  title = {Group-Aware Contrastive Regression for Action Quality Assessment},
  booktitle = {Proceedings of the IEEE/CVF International Conference on Computer Vision (ICCV)},
  pages = {7919--7928},
  year = {2021},
  url = {https://openaccess.thecvf.com/content/ICCV2021/html/Yu_Group-Aware_Contrastive_Regression_for_Action_Quality_Assessment_ICCV_2021_paper.html}
}

@inproceedings{xu2022finediving,
  author = {Xu, Jinglin and Rao, Yongming and Yu, Xumin and Chen, Guangyi and Zhou, Jie and Lu, Jiwen},
  title = {{FineDiving}: A Fine-Grained Dataset for Procedure-Aware Action Quality Assessment},
  booktitle = {Proceedings of the IEEE/CVF Conference on Computer Vision and Pattern Recognition (CVPR)},
  pages = {2949--2958},
  year = {2022},
  url = {https://openaccess.thecvf.com/content/CVPR2022/html/Xu_FineDiving_A_Fine-Grained_Dataset_for_Procedure-Aware_Action_Quality_Assessment_CVPR_2022_paper.html}
}

@inproceedings{xu2024fineparser,
  author = {Xu, Jinglin and Yin, Sibo and Zhao, Guohao and Wang, Zishuo and Peng, Yuxin},
  title = {{FineParser}: A Fine-grained Spatio-temporal Action Parser for Human-centric Action Quality Assessment},
  booktitle = {Proceedings of the IEEE/CVF Conference on Computer Vision and Pattern Recognition (CVPR)},
  pages = {14628--14637},
  year = {2024},
  url = {https://openaccess.thecvf.com/content/CVPR2024/html/Xu_FineParser_A_Fine-grained_Spatio-temporal_Action_Parser_for_Human-centric_Action_Quality_CVPR_2024_paper.html}
}

@inproceedings{fieraru2021aifit,
  author = {Fieraru, Mihai and Zanfir, Mihai and Pirlea, Silviu Cristian and Olaru, Vlad and Sminchisescu, Cristian},
  title = {{AIFit}: Automatic {3D} Human-Interpretable Feedback Models for Fitness Training},
  booktitle = {Proceedings of the IEEE/CVF Conference on Computer Vision and Pattern Recognition (CVPR)},
  pages = {9919--9928},
  year = {2021},
  url = {https://openaccess.thecvf.com/content/CVPR2021/html/Fieraru_AIFit_Automatic_3D_Human-Interpretable_Feedback_Models_for_Fitness_Training_CVPR_2021_paper.html}
}

@inproceedings{zhang2024nae,
  author = {Zhang, Shiyi and Bai, Sule and Chen, Guangyi and Chen, Lei and Lu, Jiwen and Wang, Junle and Tang, Yansong},
  title = {Narrative Action Evaluation with Prompt-Guided Multimodal Interaction},
  booktitle = {Proceedings of the IEEE/CVF Conference on Computer Vision and Pattern Recognition (CVPR)},
  pages = {18430--18439},
  year = {2024},
  url = {https://openaccess.thecvf.com/content/CVPR2024/html/Zhang_Narrative_Action_Evaluation_with_Prompt-Guided_Multimodal_Interaction_CVPR_2024_paper.html}
}

@inproceedings{ashutosh2025expertaf,
  author = {Ashutosh, Kumar and Nagarajan, Tushar and Pavlakos, Georgios and Kitani, Kris and Grauman, Kristen},
  title = {{ExpertAF}: Expert Actionable Feedback from Video},
  booktitle = {Proceedings of the IEEE/CVF Conference on Computer Vision and Pattern Recognition (CVPR)},
  pages = {13582--13594},
  year = {2025},
  url = {https://openaccess.thecvf.com/content/CVPR2025/html/Ashutosh_ExpertAF_Expert_Actionable_Feedback_from_Video_CVPR_2025_paper.html}
}

@inproceedings{li2026techcoach,
  author = {Li, Yuan-Ming and Wang, An-Lan and Zeng, Ling-An and Lin, Kun-Yu and Tang, Yu-Ming and Zheng, Wei-Shi},
  title = {{TechCoach}: Towards Technical-Point-Aware Descriptive Action Coaching},
  booktitle = {Proceedings of the AAAI Conference on Artificial Intelligence},
  volume = {40},
  number = {8},
  pages = {6699--6707},
  year = {2026},
  doi = {10.1609/aaai.v40i8.37601},
  url = {https://ojs.aaai.org/index.php/AAAI/article/view/37601}
}

@inproceedings{wang2024cprcoach,
  author = {Wang, Shunli and Wang, Shuaibing and Yang, Dingkang and Li, Mingcheng and Kuang, Haopeng and Zhao, Xiao and Su, Liuzhen and Zhai, Peng and Zhang, Lihua},
  title = {{CPR-Coach}: Recognizing Composite Error Actions based on Single-class Training},
  booktitle = {Proceedings of the IEEE/CVF Conference on Computer Vision and Pattern Recognition (CVPR)},
  pages = {18782--18792},
  year = {2024},
  url = {https://openaccess.thecvf.com/content/CVPR2024/html/Wang_CPR-Coach_Recognizing_Composite_Error_Actions_based_on_Single-class_Training_CVPR_2024_paper.html}
}

@article{yin2025flex,
  author = {Yin, Hao and Gu, Lijun and Parmar, Paritosh and Xu, Lin and Guo, Tianxiao and Liu, Xiujin and Fu, Weiwei and Zhang, Yang and Zheng, Tianyou},
  title = {{FLEX}: A Largescale Multimodal, Multiview Dataset for Learning Structured Representations for Fitness Action Quality Assessment},
  journal = {arXiv preprint arXiv:2506.03198},
  year = {2025},
  note = {Version 4, revised 2026},
  url = {https://arxiv.org/abs/2506.03198}
}

@article{zheng2026fitaqa,
  author = {Zheng, Kaili and Wang, Kaiwen and Zhu, Xun and Yang, Qingyuan and Guo, Chenyi and Wu, Ji},
  title = {{FitAQA}: A Benchmark of Fitness Action Quality Assessment for Multimodal Large Language Models},
  journal = {arXiv preprint arXiv:2608.08736},
  year = {2026},
  url = {https://arxiv.org/abs/2608.08736}
}

@inproceedings{ji2026biocoach,
  author = {Ji, Yuyang and Shen, Yixuan and Zhu, Shengjie and Kong, Yu and Liu, Feng},
  title = {From {3D} Pose to Prose: Biomechanics-Grounded Vision-Language Coaching},
  booktitle = {Proceedings of the IEEE/CVF Conference on Computer Vision and Pattern Recognition (CVPR)},
  pages = {23506--23515},
  year = {2026},
  url = {https://openaccess.thecvf.com/content/CVPR2026/html/Ji_From_3D_Pose_to_Prose_Biomechanics-Grounded_Vision-Language_Coaching_CVPR_2026_paper.html}
}

@inproceedings{parmar2022fitnessaqa,
  author = {Parmar, Paritosh and Gharat, Amol and Rhodin, Helge},
  title = {Domain Knowledge-Informed Self-supervised Representations for Workout Form Assessment},
  booktitle = {Computer Vision -- ECCV 2022},
  pages = {105--123},
  year = {2022},
  doi = {10.1007/978-3-031-19839-7_7},
  url = {https://link.springer.com/chapter/10.1007/978-3-031-19839-7_7}
}

@article{qi2026cotafa,
  author = {Qi, Mengshi and Wu, Yeteng and Yun, Wulian and Zhang, Xianlin and Ma, Huadong},
  title = {Explainable Action Form Assessment by Exploiting Multimodal Chain-of-Thoughts Reasoning},
  journal = {IEEE Transactions on Image Processing},
  volume = {35},
  pages = {6371--6384},
  year = {2026},
  doi = {10.1109/TIP.2026.3700882},
  url = {https://doi.org/10.1109/TIP.2026.3700882}
}

@article{yin2026decade,
  author = {Yin, Hao and Parmar, Paritosh and Xu, Daoliang and Zhang, Yang and Zheng, Tianyou and Fu, Weiwei},
  title = {A Decade of Action Quality Assessment: Largest Systematic Survey of Trends, Challenges, and Future Directions},
  journal = {International Journal of Computer Vision},
  volume = {134},
  number = {2},
  year = {2026},
  note = {Article 73},
  doi = {10.1007/s11263-025-02672-4},
  url = {https://link.springer.com/article/10.1007/s11263-025-02672-4}
}

@inproceedings{parmar2017olympic,
  author = {Parmar, Paritosh and Tran Morris, Brendan},
  title = {Learning to Score Olympic Events},
  booktitle = {Proceedings of the IEEE Conference on Computer Vision and Pattern Recognition (CVPR) Workshops},
  pages = {20--28},
  year = {2017},
  url = {https://openaccess.thecvf.com/content_cvpr_2017_workshops/w2/html/Parmar_Learning_to_Score_CVPR_2017_paper.html}
}

@inproceedings{doughty2018ranking,
  author = {Doughty, Hazel and Damen, Dima and Mayol-Cuevas, Walterio},
  title = {Who's Better? Who's Best? Pairwise Deep Ranking for Skill Determination},
  booktitle = {Proceedings of the IEEE Conference on Computer Vision and Pattern Recognition (CVPR)},
  pages = {6057--6066},
  year = {2018},
  url = {https://openaccess.thecvf.com/content_cvpr_2018/html/Doughty_Whos_Better_Whos_CVPR_2018_paper.html}
}

@article{xu2020fisscore,
  author = {Xu, Chengming and Fu, Yanwei and Zhang, Bing and Chen, Zitian and Jiang, Yu-Gang and Xue, Xiangyang},
  title = {Learning to Score Figure Skating Sport Videos},
  journal = {IEEE Transactions on Circuits and Systems for Video Technology},
  volume = {30},
  number = {12},
  pages = {4578--4590},
  year = {2020},
  doi = {10.1109/TCSVT.2019.2927118},
  url = {https://ieeexplore.ieee.org/document/8756030/}
}

@inproceedings{parmar2022winfail,
  author = {Parmar, Paritosh and Morris, Brendan},
  title = {Win-Fail Action Recognition},
  booktitle = {Proceedings of the IEEE/CVF Winter Conference on Applications of Computer Vision (WACV) Workshops},
  pages = {161--171},
  year = {2022},
  url = {https://openaccess.thecvf.com/content/WACV2022W/HADCV/html/Parmar_Win-Fail_Action_Recognition_WACVW_2022_paper.html}
}

@inproceedings{xu2022likert,
  author = {Xu, Angchi and Zeng, Ling-An and Zheng, Wei-Shi},
  title = {Likert Scoring With Grade Decoupling for Long-Term Action Assessment},
  booktitle = {Proceedings of the IEEE/CVF Conference on Computer Vision and Pattern Recognition (CVPR)},
  pages = {3232--3241},
  year = {2022},
  url = {https://openaccess.thecvf.com/content/CVPR2022/html/Xu_Likert_Scoring_With_Grade_Decoupling_for_Long-Term_Action_Assessment_CVPR_2022_paper.html}
}

@inproceedings{grauman2024egoexo4d,
  author    = {Grauman, Kristen and Westbury, Andrew and
               Torresani, Lorenzo and others},
  title     = {{Ego-Exo4D}: Understanding Skilled Human Activity
               from First- and Third-Person Perspectives},
  booktitle = {Proceedings of the IEEE/CVF Conference on
               Computer Vision and Pattern Recognition (CVPR)},
  pages     = {19383--19400},
  year      = {2024},
  url       = {https://openaccess.thecvf.com/content/CVPR2024/html/Grauman_Ego-Exo4D_Understanding_Skilled_Human_Activity_from_First-_and_Third-Person_Perspectives_CVPR_2024_paper.html}
}

@inproceedings{dong2024lucidaction,
  author = {Dong, Linfeng and Wang, Wei and Qiao, Yu and Sun, Xiao},
  title = {{LucidAction}: A Hierarchical and Multi-model Dataset for Comprehensive Action Quality Assessment},
  booktitle = {Advances in Neural Information Processing Systems},
  volume = {37},
  pages = {96468--96482},
  year = {2024},
  doi = {10.52202/079017-3058},
  url = {https://proceedings.neurips.cc/paper_files/paper/2024/hash/aecf6978509d8b306f74c0d09508f9bc-Abstract-Datasets_and_Benchmarks_Track.html}
}

@inproceedings{gao2017tall,
  author = {Gao, Jiyang and Sun, Chen and Yang, Zhenheng and Nevatia, Ram},
  title = {{TALL}: Temporal Activity Localization via Language Query},
  booktitle = {Proceedings of the IEEE International Conference on Computer Vision (ICCV)},
  pages = {5267--5275},
  year = {2017},
  url = {https://openaccess.thecvf.com/content_iccv_2017/html/Gao_TALL_Temporal_Activity_ICCV_2017_paper.html}
}

@inproceedings{zhang2020vidstg,
  author = {Zhang, Zhu and Zhao, Zhou and Zhao, Yang and Wang, Qi and Liu, Huasheng and Gao, Lianli},
  title = {Where Does It Exist: Spatio-Temporal Video Grounding for Multi-Form Sentences},
  booktitle = {Proceedings of the IEEE/CVF Conference on Computer Vision and Pattern Recognition (CVPR)},
  pages = {10668--10677},
  year = {2020},
  url = {https://openaccess.thecvf.com/content_CVPR_2020/html/Zhang_Where_Does_It_Exist_Spatio-Temporal_Video_Grounding_for_Multi-Form_Sentences_CVPR_2020_paper.html}
}

@inproceedings{yang2022tubedetr,
  author = {Yang, Antoine and Miech, Antoine and Sivic, Josef and Laptev, Ivan and Schmid, Cordelia},
  title = {{TubeDETR}: Spatio-Temporal Video Grounding With Transformers},
  booktitle = {Proceedings of the IEEE/CVF Conference on Computer Vision and Pattern Recognition (CVPR)},
  pages = {16442--16453},
  year = {2022},
  url = {https://openaccess.thecvf.com/content/CVPR2022/html/Yang_TubeDETR_Spatio-Temporal_Video_Grounding_With_Transformers_CVPR_2022_paper.html}
}

@inproceedings{jin2022stcat,
  author = {Jin, Yang and Li, Yongzhi and Yuan, Zehuan and Mu, Yadong},
  title = {Embracing Consistency: A One-Stage Approach for Spatio-Temporal Video Grounding},
  booktitle = {Advances in Neural Information Processing Systems},
  volume = {35},
  pages = {29192--29204},
  year = {2022},
  doi = {10.52202/068431-2117},
  url = {https://papers.nips.cc/paper_files/paper/2022/hash/bc18c538d983cea434f9281148d43e1e-Abstract-Conference.html}
}

@inproceedings{gu2024cgstvg,
  author = {Gu, Xin and Fan, Heng and Huang, Yan and Luo, Tiejian and Zhang, Libo},
  title = {Context-Guided Spatio-Temporal Video Grounding},
  booktitle = {Proceedings of the IEEE/CVF Conference on Computer Vision and Pattern Recognition (CVPR)},
  pages = {18330--18339},
  year = {2024},
  url = {https://openaccess.thecvf.com/content/CVPR2024/html/Gu_Context-Guided_Spatio-Temporal_Video_Grounding_CVPR_2024_paper.html}
}

@inproceedings{garg2025stpro,
  author = {Garg, Aaryan and Kumar, Akash and Rawat, Yogesh S.},
  title = {{STPro}: Spatial and Temporal Progressive Learning for Weakly Supervised Spatio-Temporal Grounding},
  booktitle = {Proceedings of the IEEE/CVF Conference on Computer Vision and Pattern Recognition (CVPR)},
  pages = {3384--3394},
  year = {2025},
  url = {https://openaccess.thecvf.com/content/CVPR2025/html/Garg_STPro_Spatial_and_Temporal_Progressive_Learning_for_Weakly_Supervised_Spatio-Temporal_CVPR_2025_paper.html}
}

@inproceedings{yan2024visa,
  author = {Yan, Cilin and Wang, Haochen and Yan, Shilin and Jiang, Xiaolong and Hu, Yao and Kang, Guoliang and Xie, Weidi and Gavves, Efstratios},
  title = {{VISA}: Reasoning Video Object Segmentation via Large Language Models},
  booktitle = {European Conference on Computer Vision (ECCV)},
  pages = {98--115},
  year = {2024},
  doi = {10.1007/978-3-031-72633-0_6},
  url = {https://link.springer.com/chapter/10.1007/978-3-031-72633-0_6}
}

@inproceedings{gao2026sarlstg,
  author = {Gao, Hong and Xu, Xiangkai and Zhong, Bin and Yin, Junjie and Kang, Fangyu and Xu, Yutong and Dong, Xiugang and Gao, Xurui and Zhang, Min-Ling},
  title = {{SARL-STG}: A Spatially Aware Reinforcement Learning Framework for Refining {MLLMs} in Spatio-Temporal Video Grounding},
  booktitle = {Proceedings of the IEEE/CVF Conference on Computer Vision and Pattern Recognition (CVPR)},
  pages = {24630--24639},
  year = {2026},
  url = {https://openaccess.thecvf.com/content/CVPR2026/html/Gao_SARL-STG_A_Spatially_Aware_Reinforcement_Learning_Framework_for_Refining_MLLMs_CVPR_2026_paper.html}
}

@inproceedings{wei2022chainofthought,
  author = {Wei, Jason and Wang, Xuezhi and Schuurmans, Dale and Bosma, Maarten and Ichter, Brian and Xia, Fei and Chi, Ed and Le, Quoc V. and Zhou, Denny},
  title = {Chain-of-Thought Prompting Elicits Reasoning in Large Language Models},
  booktitle = {Advances in Neural Information Processing Systems},
  volume = {35},
  pages = {24824--24837},
  year = {2022},
  doi = {10.52202/068431-1800},
  url = {https://proceedings.neurips.cc/paper_files/paper/2022/hash/9d5609613524ecf4f15af0f7b31abca4-Abstract-Conference.html}
}

@article{shao2024deepseekmath,
  title = {{DeepSeekMath}: Pushing the Limits of Mathematical Reasoning in Open Language Models},
  author = {Shao, Zhihong and Wang, Peiyi and Zhu, Qihao and Xu, Runxin and Song, Junxiao and Bi, Xiao and Zhang, Haowei and Zhang, Mingchuan and Li, Y. K. and Wu, Y. and Guo, Daya},
  journal = {arXiv preprint arXiv:2402.03300},
  year = {2024},
  url = {https://arxiv.org/abs/2402.03300}
}

@inproceedings{gong2026veason,
  title = {Reinforcing Video Object Segmentation to Think before it Segments},
  author = {Gong, Sitong and Zhuge, Yunzhi and Zhang, Lu and Yu, Jiazuo and Zhang, Pingping and Jia, Xu and Lu, Huchuan},
  booktitle = {Proceedings of the IEEE/CVF Conference on Computer Vision and Pattern Recognition},
  pages = {3835--3844},
  year = {2026},
  url = {https://openaccess.thecvf.com/content/CVPR2026/html/Gong_Reinforcing_Video_Object_Segmentation_to_Think_before_it_Segments_CVPR_2026_paper.html}
}

@inproceedings{panchal2024qevd,
  title = {What to Say and When to Say it: Live Fitness Coaching as a Testbed for Situated Interaction},
  author = {Panchal, Sunny and Bhattacharyya, Apratim and Berger, Guillaume and Mercier, Antoine and B{\"o}hm, Cornelius and Dietrichkeit, Florian and Pourreza, Reza and Li, Xuanlin and Madan, Pulkit and Lee, Mingu and Todorovich, Mark and Bax, Ingo and Memisevic, Roland},
  booktitle = {Advances in Neural Information Processing Systems},
  volume = {37},
  pages = {75853--75882},
  year = {2024},
  doi = {10.52202/079017-2415},
  url = {https://proceedings.neurips.cc/paper_files/paper/2024/hash/8aa695b5d6bf9e958d4e56b22c9b859d-Abstract-Datasets_and_Benchmarks_Track.html}
}

@inproceedings{meng2026openo3,
  title = {{Open-o3-Video}: Grounded Video Reasoning with Explicit Spatio-Temporal Evidence},
  author = {Meng, Jiahao and Li, Xiangtai and Wang, Haochen and Yue, Tan and Zhang, Tao and Kong, Lingdong and Tong, Yunhai and Wang, Anran and Teng, Zhiyang and Wang, Yujing and Wang, Zhuochen},
  booktitle = {Proceedings of the 43rd International Conference on Machine Learning},
  series = {Proceedings of Machine Learning Research},
  volume = {306},
  pages = {87958--87979},
  year = {2026},
  url = {https://proceedings.mlr.press/v306/meng26e.html}
}

@article{chen2026ctvg,
  title = {Grounding with Confidence: Controllable Generative Video Temporal Grounding},
  author = {Chen, Jinhao and Cui, Benlei and Jia, Ruijian and Wang, Ziheng and Wo, Tianyu and Sun, Pengfei and Huang, Longtao and Xue, Hui and Yang, Yitong and Hong, Haiwen},
  journal = {arXiv preprint arXiv:2609.39883},
  year = {2026},
  url = {https://arxiv.org/abs/2609.39883}
}

@article{zhu2026timelens2,
  title = {{TimeLens2}: Generalist Video Temporal Grounding with Multimodal {LLMs}},
  author = {Zhu, Yuhan and Ma, Changlian and Zeng, Xiangyu and Li, Xinhao and Zhang, Zhiqiu and Li, Songze and Zhang, Jun and Jiang, Tianxiang and Yang, Yuandong and Yan, Ziang and Wang, Zikang and Chen, Xinyu and Chen, Haoran and Zhang, Shaowei and Wang, Limin},
  journal = {arXiv preprint arXiv:2607.17423},
  year = {2026},
  url = {https://arxiv.org/abs/2607.17423}
}

@inproceedings{zhang2020bertscore,
  title = {{BERTScore}: Evaluating Text Generation with {BERT}},
  author = {Zhang, Tianyi and Kishore, Varsha and Wu, Felix and Weinberger, Kilian Q. and Artzi, Yoav},
  booktitle = {International Conference on Learning Representations},
  year = {2020},
  url = {https://arxiv.org/abs/1904.09675}
}

@inproceedings{banerjee2005meteor,
  title = {{METEOR}: An Automatic Metric for {MT} Evaluation with Improved Correlation with Human Judgments},
  author = {Banerjee, Satanjeev and Lavie, Alon},
  booktitle = {Proceedings of the ACL Workshop on Intrinsic and Extrinsic Evaluation Measures for Machine Translation and/or Summarization},
  pages = {65--72},
  year = {2005},
  url = {https://aclanthology.org/W05-0909/}
}

@inproceedings{lin2004rouge,
  title = {{ROUGE}: A Package for Automatic Evaluation of Summaries},
  author = {Lin, Chin-Yew},
  booktitle = {Text Summarization Branches Out},
  pages = {74--81},
  year = {2004},
  url = {https://aclanthology.org/W04-1013/}
}

@inproceedings{khirodkar2024sapiens,
  author = {Khirodkar, Rawal and Bagautdinov, Timur and Martinez, Julieta and Zhaoen, Su and James, Austin and Selednik, Peter and Anderson, Stuart and Saito, Shunsuke},
  title = {{Sapiens}: Foundation for Human Vision Models},
  booktitle = {European Conference on Computer Vision (ECCV)},
  pages = {206--228},
  year = {2024},
  doi = {10.1007/978-3-031-73235-5_12},
  url = {https://link.springer.com/chapter/10.1007/978-3-031-73235-5_12}
}

@inproceedings{li2024egoexofitness,
  author    = {Li, Yuan-Ming and Huang, Wei-Jin and
               Wang, An-Lan and Zeng, Ling-An and
               Meng, Jing-Ke and Zheng, Wei-Shi},
  title     = {{EgoExo-Fitness}: Towards Egocentric and
               Exocentric Full-Body Action Understanding},
  booktitle = {European Conference on Computer Vision},
  pages     = {363--382},
  year      = {2024},
  organization = {Springer},
  doi       = {10.1007/978-3-031-72661-3_21},
  url       = {https://link.springer.com/chapter/10.1007/978-3-031-72661-3_21}
}

@article{lyu2022rtmdet,
  author = {Lyu, Chengqi and Zhang, Wenwei and Huang, Haian and Zhou, Yue and Wang, Yudong and Liu, Yanyi and Zhang, Shilong and Chen, Kai},
  title = {{RTMDet}: An Empirical Study of Designing Real-Time Object Detectors},
  journal = {arXiv preprint arXiv:2212.07784},
  year = {2022},
  url = {https://arxiv.org/abs/2212.07784}
}

@inproceedings{dibenedetto2025aispotme,
  author = {Dibenedetto, Gaetano and Musacchio, Elio and Polignano, Marco and Lops, Pasquale},
  title = {{AI}, Spot Me! Multimodal Models in the Gym},
  booktitle = {Joint Proceedings of the Thematic Workshops at {Ital-IA} 2025},
  series = {CEUR Workshop Proceedings},
  volume = {4121},
  year = {2025},
  url = {https://ceur-ws.org/Vol-4121/Ital-IA_2025_paper_23.pdf}
}

@inproceedings{hu2022lora,
  author = {Hu, Edward J. and Shen, Yelong and Wallis, Phillip and Allen-Zhu, Zeyuan and Li, Yuanzhi and Wang, Shean and Wang, Lu and Chen, Weizhu},
  title = {{LoRA}: Low-Rank Adaptation of Large Language Models},
  booktitle = {International Conference on Learning Representations},
  year = {2022},
  url = {https://openreview.net/forum?id=nZeVKeeFYf9}
}

@misc{qwenteam2026qwen35,
  author = {{Qwen Team}},
  title = {{Qwen3.5}: Towards Native Multimodal Agents},
  howpublished = {\href{https://qwen.ai/blog?id=qwen3.5}{Model release}},
  month = feb,
  year = {2026},
  url = {https://qwen.ai/blog?id=qwen3.5}
}

@misc{qwenteam2026qwen38,
  author = {{Qwen Team}},
  title = {{Qwen3.8-27B}},
  howpublished = {\href{https://huggingface.co/Qwen/Qwen3.8-27B}{Model card}},
  month = aug,
  year = {2026},
  url = {https://huggingface.co/Qwen/Qwen3.8-27B}
}

@misc{deepmind2026gemini4argon,
  author = {{Google DeepMind}},
  title = {{Gemini 4 Argon}},
  howpublished = {\href{https://deepmind.google/models/model-cards/gemini-4-argon/}{Model card}},
  month = oct,
  year = {2026},
  url = {https://deepmind.google/models/model-cards/gemini-4-argon/}
}

@misc{openai2026gpt61sol,
  author = {{OpenAI}},
  title = {Addendum to {GPT-6 Astra} System Card: {GPT-6.1 Sol}},
  howpublished = {\href{https://deploymentsafety.openai.com/gpt-6-1-sol}{OpenAI Deployment Safety Hub}},
  month = sep,
  year = {2026},
  url = {https://deploymentsafety.openai.com/gpt-6-1-sol}
}

@inproceedings{loshchilov2019adamw,
  author = {Loshchilov, Ilya and Hutter, Frank},
  title = {Decoupled Weight Decay Regularization},
  booktitle = {International Conference on Learning Representations},
  year = {2019},
  url = {https://openreview.net/forum?id=Bkg6RiCqY7}
}

@misc{coco2017keypoints,
  author = {{COCO Consortium}},
  title = {{COCO} 2017 Keypoint Detection Task},
  howpublished = {\href{https://cocodataset.org/\#keypoints-2017}{Challenge documentation}},
  year = {2017},
  url = {https://cocodataset.org/#keypoints-2017}
}
}

\clearpage
\maketitlesupplementary
\appendix
\setcounter{figure}{0}
\setcounter{table}{0}
\renewcommand{\thefigure}{S\arabic{figure}}
\renewcommand{\thetable}{S\arabic{table}}
\renewcommand{\theHfigure}{supp.\arabic{figure}}
\renewcommand{\theHtable}{supp.\arabic{table}}

\lstset{
  basicstyle=\ttfamily\footnotesize,
  breaklines=true,
  columns=fullflexible,
  keepspaces=true,
  showstringspaces=false,
  upquote=true,
  literate={–}{{\textendash}}1,
  aboveskip=0.45em,
  belowskip=0.45em,
  xleftmargin=0.25em
}

\noindent This supplement documents the benchmark and experiment settings,
reference-conditioned localization, and assessment prompts.

\section{Benchmark Construction}
\label{sec:benchmark}

\paragraph{Sources and splits.}
The Spatio-Temporally Grounded Action Quality Assessment (STG-AQA)
benchmark contains 876 clips covering 12 exercise categories in each of
EgoExo-Fitness~\cite{li2024egoexofitness} and QEVD. For EgoExo-Fitness, we use the front-facing
exocentric view and retain the source exercise standards, judgments, and
comments. QEVD contains 261 FIT-300k clips, 96 COACH clips, 48 COACH
Benchmark clips, and 116 COACH Competition clips. The COACH subsets provide
FitAQA~\cite{zheng2026fitaqa} error descriptions and time intervals. FIT-300k adds quality
assessment samples. We partition deduplicated clips by source recording
group (57 EgoExo-Fitness groups and 423 QEVD groups) into train,
validation, and test. No group crosses a split, and all exercise categories
appear in each split.

\begin{table}[!htb]
  \centering
  \caption{\textbf{Clip counts by split and overall reference label.}
  Missing indicates that no overall judgment is available for scoring.}
  \label{tab:supp-split-counts}
  \footnotesize
  \setlength{\tabcolsep}{3pt}
  \begin{tabular}{@{}llrrrrr@{}}
    \toprule
    Dataset & Split & Groups & Pass & Fail & Missing & Total \\
    \midrule
    EgoExo-Fitness & Train      & 31  & 102 & 88  & 23 & 213 \\
                   & Validation & 11  & 32  & 31  & 9  & 72 \\
                   & Test       & 15  & 31  & 32  & 7  & 70 \\
    \addlinespace
    QEVD           & Train      & 245 & 160 & 152 & 1  & 313 \\
                   & Validation & 90  & 54  & 48  & 1  & 103 \\
                   & Test       & 88  & 53  & 52  & 0  & 105 \\
    \bottomrule
  \end{tabular}
\end{table}

\paragraph{Exercise distribution.}
Tables~\ref{tab:supp-egoexo-actions} and~\ref{tab:supp-qevd-actions}
list the 12 exercise categories in each dataset and their split-level
label distributions. Counts use one overall judgment per clip.
\(P\), \(F\), and \(U\) indicate pass, fail, and unavailable overall
labels, respectively. The counts include all 876 clips.
EgoExo-Fitness has 165 pass, 151 fail, and 39 unlabeled clips, and
QEVD has 267 pass, 252 fail, and 2 unlabeled clips.
All categories appear in each split.

\begin{table*}[!t]
  \centering
  \small
  \caption{\textbf{EgoExo-Fitness exercise distribution.}
  Each cell under a split or All gives \(P/F/U\). The final column
  gives the total number of clips.}
  \label{tab:supp-egoexo-actions}
  \begin{tabularx}{\linewidth}{@{}Xrrrrr@{}}
    \toprule
    Exercise & Train & Validation & Test & All & Clips \\
    \midrule
    Clap jacks & 13 / 1 / 1 & 2 / 1 / 1 & 3 / 0 / 1 & 18 / 2 / 3 & 23 \\
    High knees & 0 / 7 / 6 & 0 / 3 / 1 & 0 / 4 / 1 & 0 / 14 / 8 & 22 \\
    Jumping jacks & 16 / 2 / 0 & 5 / 1 / 0 & 6 / 1 / 0 & 27 / 4 / 0 & 31 \\
    Kneeling side torso twist & 17 / 8 / 2 & 6 / 3 / 1 & 6 / 3 / 1 & 29 / 14 / 4 & 47 \\
    Kneeling push-up & 7 / 1 / 2 & 2 / 1 / 1 & 2 / 1 / 1 & 11 / 3 / 4 & 18 \\
    Lunge with knee lift & 3 / 5 / 0 & 0 / 2 / 0 & 1 / 1 / 0 & 4 / 8 / 0 & 12 \\
    Reverse lunge & 3 / 10 / 0 & 2 / 3 / 0 & 1 / 3 / 0 & 6 / 16 / 0 & 22 \\
    Push-up & 8 / 3 / 0 & 3 / 1 / 0 & 2 / 2 / 0 & 13 / 6 / 0 & 19 \\
    Shoulder bridge & 25 / 5 / 5 & 8 / 2 / 2 & 6 / 1 / 2 & 39 / 8 / 9 & 56 \\
    Side knee raise and abdominal contraction & 5 / 10 / 1 & 2 / 3 / 1 & 2 / 3 / 0 & 9 / 16 / 2 & 27 \\
    Sit-up & 4 / 17 / 5 & 2 / 5 / 2 & 2 / 5 / 1 & 8 / 27 / 8 & 43 \\
    Sumo squat & 1 / 19 / 1 & 0 / 6 / 0 & 0 / 8 / 0 & 1 / 33 / 1 & 35 \\
    \midrule
    \textbf{Total} & 102 / 88 / 23 & 32 / 31 / 9 & 31 / 32 / 7 & 165 / 151 / 39 & 355 \\
    \bottomrule
  \end{tabularx}
\end{table*}

\begin{table*}[!t]
  \centering
  \small
  \caption{\textbf{QEVD exercise distribution.}
  Each cell under a split or All gives \(P/F/U\). The final column
  gives the total number of clips.}
  \label{tab:supp-qevd-actions}
  \begin{tabularx}{\linewidth}{@{}Xrrrrr@{}}
    \toprule
    Exercise & Train & Validation & Test & All & Clips \\
    \midrule
    Butt kicks & 10 / 23 / 0 & 4 / 7 / 0 & 3 / 8 / 0 & 17 / 38 / 0 & 55 \\
    Forward lunge & 9 / 10 / 0 & 3 / 4 / 0 & 3 / 3 / 0 & 15 / 17 / 0 & 32 \\
    High knees & 10 / 19 / 0 & 4 / 6 / 0 & 3 / 7 / 0 & 17 / 32 / 0 & 49 \\
    Jumping jack & 9 / 49 / 0 & 3 / 16 / 0 & 3 / 16 / 0 & 15 / 81 / 0 & 96 \\
    Jumping lunge & 10 / 6 / 0 & 3 / 2 / 0 & 3 / 2 / 0 & 16 / 10 / 0 & 26 \\
    Mountain climbers & 4 / 4 / 0 & 2 / 1 / 0 & 2 / 1 / 0 & 8 / 6 / 0 & 14 \\
    Posterior deltoid stretch & 9 / 13 / 0 & 3 / 4 / 0 & 3 / 4 / 0 & 15 / 21 / 0 & 36 \\
    Push-up & 22 / 10 / 1 & 7 / 3 / 1 & 7 / 4 / 0 & 36 / 17 / 2 & 55 \\
    Quick feet & 9 / 4 / 0 & 3 / 1 / 0 & 3 / 1 / 0 & 15 / 6 / 0 & 21 \\
    Squat & 50 / 6 / 0 & 16 / 2 / 0 & 17 / 2 / 0 & 83 / 10 / 0 & 93 \\
    Up-down plank & 8 / 1 / 0 & 3 / 0 / 0 & 3 / 1 / 0 & 14 / 2 / 0 & 16 \\
    Vertical jump & 10 / 7 / 0 & 3 / 2 / 0 & 3 / 3 / 0 & 16 / 12 / 0 & 28 \\
    \midrule
    \textbf{Total} & 160 / 152 / 1 & 54 / 48 / 1 & 53 / 52 / 0 & 267 / 252 / 2 & 521 \\
    \bottomrule
  \end{tabularx}
\end{table*}

\paragraph{QEVD test composition.}
The QEVD test split contains clips from four source subsets. FIT-300k supplies all
53 test passes and 2 of the 52 test fails. The other 50 fails comprise 15
COACH, 6 COACH Benchmark, and 29 COACH Competition clips.

\paragraph{Annotation and review.}
For EgoExo-Fitness, exercise standards and correct demonstrations guide
temporal annotation. Depending on the exercise, Qwen3.8-27B~\cite{qwenteam2026qwen38} proposes
intervals for visual review or an interactive multimodal assistant
marks intervals directly. Disputed boundaries are checked on native RGB
frames. For QEVD, inherited FitAQA intervals are aligned to the benchmark
clips using crop offsets and native frame rates. RTMDet-M~\cite{lyu2022rtmdet}
person detections and Sapiens-1B~\cite{khirodkar2024sapiens} poses help
identify the relevant body regions.
After associating the performer across frames and checking keypoint
confidence and geometry, we enclose the error-related joints in padded
boxes and verify them visually. For sideways QEVD clips (66 train, 12
validation, 8 test), we rotate pixels and boxes together by
$90^\circ$ clockwise, preserving frame identity and clip-relative time.

For failed clips, Gemini 4 Argon~\cite{deepmind2026gemini4argon} uses the RGB evidence, source
annotations, and exercise guidelines to restate each error
(\emph{What}) and suggest an actionable correction (\emph{Feedback}).
\emph{When} and \emph{Where} retain the associated reference intervals
and boxes. Pass clips use a fixed no-error template; clips with unknown
judgments retain available annotations. Three fitness enthusiasts
collectively reviewed all clips. They first checked judgments and
reported errors against the video, excluding judgments with too little
visual evidence. For supported errors, they verified the error-to-interval
associations and corrected inaccurate time boundaries and misplaced
boxes. They then checked that each suggested correction addressed the
verified error and followed the exercise guidelines, revising it as needed.

\begin{figure*}[!t]
  \centering
  \begin{minipage}[t]{0.475\linewidth}
    \centering
    \textbf{(a) QEVD: Jumping jack}\\[2pt]
    \includegraphics[width=\linewidth,height=42mm,keepaspectratio]{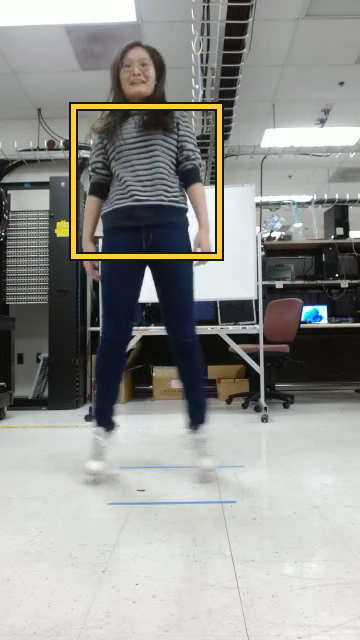}\\[-1pt]
    {\footnotesize $t = 18.21$\,s; upper-limb box shown.}\\[4pt]
    \raggedright\small
    \textbf{What:} The arms stay down at the sides of the torso while
    the legs jump apart and back together, except for a single overhead
    raise at the end of the segment.\\
    \textbf{When / Where:} Full interval $[12.94,22.27]$\,s;
    upper-limb boxes on annotated frames.\\
    \textbf{Feedback:} Raise your arms overhead as your legs jump
    apart and lower them to your sides as your feet return together on
    every repetition.
  \end{minipage}\hfill
  \begin{minipage}[t]{0.475\linewidth}
    \centering
    \textbf{(b) EgoExo-Fitness: High knees}\\[2pt]
    \includegraphics[width=\linewidth,height=42mm,keepaspectratio]{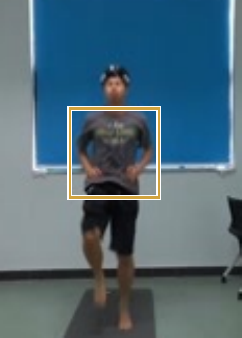}\\[-1pt]
    {\footnotesize $t = 2.10$\,s; upper-limb box shown.}\\[4pt]
    \raggedright\small
    \textbf{What:} The arms stay held near the waist instead of
    swinging during the high-knee steps.\\
    \textbf{When / Where:} Full interval $[0.00,8.83]$\,s;
    upper-limb boxes on annotated frames.\\
    \textbf{Feedback:} Swing your arms in rhythm with the
    alternating knee lifts.
  \end{minipage}
  \caption{\textbf{Two reference annotations.} Both clips have an
  overall \texttt{fail} label and one error is shown per clip. Both the
  QEVD training example and the EgoExo-Fitness test example have full
  temporal intervals and reference boxes for the selected error. The
  EgoExo-Fitness frame is cropped for display. The QEVD image and its
  reference box are rotated together.}
  \label{fig:supp-annotation-examples}
\end{figure*}

\section{Implementation and Evaluation Protocol}
\label{sec:implementation}

\subsection{Weighted CoT Supervised Fine-Tuning}

We adapt Qwen3.5-4B~\cite{qwenteam2026qwen35} separately for EgoExo-Fitness and QEVD. All
adapters use low-rank adaptation (LoRA)~\cite{hu2022lora} with rank 16, scale parameter
32, zero dropout, and no trainable biases. We adapt the query, key,
value, and output projections in attention and the gate, up, and
down projections in the feed-forward layers. We train with AdamW~\cite{loshchilov2019adamw},
weight decay 0.01, gradient clipping at 1, and four GPUs. Weighted
chain-of-thought (CoT)~\cite{wei2022chainofthought} supervision places
error evidence before the overall judgment and corrective feedback.
We compute independent token-average losses for the
full report, the \texttt{Overall} decision, the first evidence token
that distinguishes a pass from a fail, and the feedback text.
Table~\ref{tab:supp-sft-config} gives their weights and the optimization
settings for each dataset.

\begin{table*}[!t]
\centering
\small
\setlength{\tabcolsep}{5pt}
\caption{Weighted CoT fine-tuning configurations. Loss weights are ordered as
(full report, decision, branch, feedback). Epoch counts describe the
weighted training runs.}
\label{tab:supp-sft-config}
\begin{tabularx}{\linewidth}{@{}Xcccc@{}}
\toprule
Run & Epochs & Learning rate & Weights & Seed \\
\midrule
EgoExo-Fitness, weighted CoT & 3 & $3\times10^{-5}$ & $(1,.25,.50,.35)$ & 42 \\
QEVD, weighted CoT & 3 & $6\times10^{-5}$ & $(.50,.35,.75,.60)$ & 42 \\
\bottomrule
\end{tabularx}
\end{table*}

\paragraph{EgoExo-Fitness.}
Weighted CoT starts from a task-adapted CoT checkpoint and applies a
1.26 multiplier to fail examples. We accumulate gradients over two
clips per GPU. The reported adapter
interpolates the LoRA factors of the weighted checkpoint and
its feedback-refined continuation, with coefficients 0.35
and 0.65, respectively.

\paragraph{QEVD.}
Weighted CoT starts from the base model, balances pass and fail within
each action by sample weighting, and applies the auxiliary feedback
term only on fail clips. We accumulate gradients over four clips per GPU.

\subsection{GAR Policy Optimization}

For each dataset, group relative policy optimization (GRPO)~\cite{shao2024deepseekmath} starts from
the reported CoT adapter and uses a frozen copy as the reference policy.
The geometry-aware reward (GAR) is a weighted average over components
whose scores are defined and whose weights are positive for the clip.
An absent prediction for an available reference receives zero overlap.
Clips without a reference component do not activate that component. The
reward weights below apply before this per-clip renormalization.

\begin{table}[!t]
\centering
\small
\setlength{\tabcolsep}{4pt}
\caption{GAR configurations for the final models. The policy clipping
radius is $\epsilon=0.2$, the group size is $G=4$, and both runs use AdamW
with learning rate $8\times10^{-6}$ and seed 42.}
\label{tab:supp-gar-config}
\begin{tabularx}{\linewidth}{@{}Xcc@{}}
\toprule
Setting & EgoExo-Fitness & QEVD \\
\midrule
Decision, temporal, spatial, format weights
    & $(.45,.15,.25,.05)$ & $(.15,.40,.45,0)$ \\
Proximity mixing weight $\alpha$ & 0 & 0.12 \\
Reward standard deviation floor $\tau$ & 0 & 0.035 \\
Frozen-reference KL weight & 0.05 & 0.06 \\
Training clips & 183 & 311 \\
GPUs & 8 & 4 \\
Rollout token budget & 768 & 1,536 \\
Inference token budget & 1,536 & 1,536 \\
\bottomrule
\end{tabularx}
\end{table}

EgoExo-Fitness uses the four-term GAR variant after one pass over the
training set. QEVD uses the decision, temporal, and spatial components.
The temporal proximity term uses a 0.5-second reference duration floor.
The EgoExo-Fitness five-term ablation uses an additional
ROUGE-L feedback reward with weight 0.10 on failed clips with reference
feedback. The final four-term run drops that term.

\subsection{Inference Inputs and Report Format}

Each assessment receives an exercise clip, an exercise name, and
public, exercise-specific technique notes. The prompt also gives the
clip duration and the aliases and timestamps of the supplied RGB
snapshots. For a clip of duration $L$ seconds with $M$ frames in its
public sampling grid, we select
$\min(M,32,\max(2,\lceil L\rceil))$ anchors approximately uniformly over
the grid, including its endpoints when at least two frames are
available. Their aliases are ordered chronologically as
\texttt{S1}, \texttt{S2}, and so on. They index only the displayed
anchor list. All timestamps are in seconds relative to clip start and
are displayed to one decimal place. The anchor selection and technique
notes use the public video and exercise metadata independently of the
reference error descriptions, intervals, and boxes supplied during
teacher annotation. Models of different families receive the same anchors,
with family-specific visual encodings. For the adapted models, we sample
video at a target rate of 8 frames per second, add the anchors, and cap
the combined grid at 256 frames while retaining all anchors.
Local zero-shot baselines on QEVD
target 3 frames per second. We use greedy decoding for adapted
models and stop at \texttt{</answer>}.

\paragraph{Prompt and fields.}
Both formats ask the model to mark \texttt{fail} for clear form errors
during active execution, ignoring setup, rest, and ambiguous or minor
deviations. In the CoT format, \texttt{What} names a visible error,
\texttt{When} gives one or more intervals, and \texttt{Where} cites a
snapshot and its timestamp with an integer \texttt{xyxy} box on a
$0$--$1000$ grid. Each feedback entry repeats the error and gives one
actionable correction. QEVD limits the report to four distinct errors,
groups recurrences under one error index, and merges touching or
overlapping intervals. Both CoT prompts allow \texttt{When: unavailable}
and omission of \texttt{Where} when visual support is insufficient.
A pass report pairs \texttt{No errors.} in the evidence block with
\texttt{Overall: pass} and \texttt{Feedback: Overall execution is good.}
in the answer block. In the answer-only format the model returns only
\texttt{<answer>} with \texttt{Overall} and one unindexed \texttt{Feedback}
field. The listing gives an illustrative input and possible outputs.
The exact system messages and four dataset-by-format user templates
appear in \cref{sec:full-prompts}.

\begin{lstlisting}[basicstyle=\ttfamily\footnotesize,columns=fullflexible,keepspaces=true,breaklines=true]
Exercise: Dumbbell curl
Technique notes:
- Keep the wrist neutral throughout the lift.
Clip length: 3.0 s.
Snapshots (label @ seconds): S1 @ 0.0, S2 @ 1.5, S3 @ 3.0

<evidence>
E1 What: The left wrist bends back during the lift.
When: [1.2, 2.6] s
Where:
  S2 @ 1.5 s = [110,290,182,425]
</evidence>
<answer>
Overall: fail
Feedback E1: The left wrist bends back. Keep it straight as you lift.
</answer>

<answer>
Overall: fail
Feedback: The left wrist bends back. Keep it straight as you lift.
</answer>
\end{lstlisting}

\paragraph{Parsing and aggregation.}
Each metric uses its reference-defined test cohort. For decision scores,
a missing or invalid judgment counts as incorrect on a clip with an
overall label. The parser checks snapshot aliases, timestamps, boxes,
and interval membership before turning evidence into scored predictions.
A malformed localization field can coexist with a valid decision.
A missing interval or box contributes no overlap against available
reference evidence. Individual text and geometry metrics are aggregated
over eligible reference clips, using the field-specific evaluation
protocol in the main paper.

\section{Reference-Conditioned Localization on QEVD}
\label{sec:diagnostic-controls}
\label{sec:reference-conditioned}

\paragraph{Setup.}
We run the final QEVD GAR checkpoint on a curated localization probe
that controls which reference information is available. We select one
reference error with a single interval and annotated boxes within it
per clip, use a seeded round-robin by exercise, and obtain 12
failed clips covering 12 exercises. We fix the cohort before inspecting
the model predictions. We reuse the public RGB frames, anchor
timestamps, report format, and greedy decoding budget of the standard
evaluation.

In the \emph{What given} condition the model receives the reference error
description and predicts when it occurs. In the \emph{What and When given}
condition it additionally receives the reference interval and predicts
boxes at its RGB anchors. We parse those boxes using the supplied interval
in place of the generated \emph{When}. In the end-to-end report, box
validity depends on the generated interval. Both protocols require a
valid \texttt{fail} answer. We compare the probe's single error entry
with the corresponding text-matched error in the archived report,
using the same references and geometry metrics. The archived errors are
matched one-to-one to reference errors by maximizing the sum of BERTScore
F1~\cite{zhang2020bertscore} similarities between their \emph{What} descriptions.
A missing or unusable
required field receives zero. Four clips contain multiple annotated
errors, and two selected errors receive no text match in the archived
reports. The differences combine the effects of providing reference
information and focusing the report on one error.

\begin{table}[!htb]
  \centering
  \small
  \caption{Reference-conditioned localization on 12 QEVD errors. Scores
  are mean per-error IoUs scaled by 100. Improved counts compare the two
  predictions for the same reference error.}
  \label{tab:reference-conditioned}
  \begin{tabularx}{\linewidth}{@{}Xcc@{}}
    \toprule
    & Temporal IoU & Spatial IoU \\
    \midrule
    Reference input & What & What and When \\
    End-to-end & 16.91 & 15.95 \\
    Conditioned & 29.62 & 40.31 \\
    Gain & \(+12.71\) & \(+24.36\) \\
    Improved & 7 / 12 & 9 / 12 \\
    \bottomrule
  \end{tabularx}
\end{table}

\paragraph{Results.}
Both scores improve with reference information (\cref{tab:reference-conditioned}).
Temporal IoU rises from 16.91 to 29.62 when the reference error description
is supplied, and spatial IoU rises from 15.95 to 40.31 when both the
description and time interval are supplied. Restricting the comparison to
the 10 selected errors with an archived text match, temporal IoU rises
from 20.30 to 29.28 and spatial IoU rises from 19.14 to 37.47.

\paragraph{Discussion.}
These gains highlight the difficulty of end-to-end STG-AQA, which
requires the model to discover deviations from exercise guidelines and
associate each error with its temporal and spatial evidence. Providing
the reference \emph{What} specifies the error to localize, and supplying
\emph{When} further fixes the relevant time window. These conditions
substantially simplify localization for the model on this 12-clip probe.

\section{Assessment Prompts}
\label{sec:full-prompts}

The user templates interpolate the exercise name, public technique notes,
clip duration, and RGB anchor labels and timestamps. The sampled video and
RGB anchors are supplied as visual inputs. The listings retain the
original message text.

\subsection{System Messages}
\noindent\textbf{CoT}\par\nopagebreak
\begin{lstlisting}
You assess exercise technique from video. Put brief observations in <evidence> and the decision and coaching feedback in <answer>. Use the video to fill the fields.
\end{lstlisting}
\Needspace{4\baselineskip}
\noindent\textbf{Answer-only}\par\nopagebreak
\begin{lstlisting}
You assess exercise technique from video. Put the decision and coaching feedback in <answer>. Use the video to fill the fields.
\end{lstlisting}

\subsection{EgoExo-Fitness User Messages}
\noindent\textbf{CoT}\par\nopagebreak
\begin{lstlisting}
Judge the exercise in the video using the technique notes. Mark fail only for a clear form error during active execution. Ignore setup, rest, and minor or ambiguous deviations. Write in English.

Exercise: {action}
Technique notes:
{notes}
Clip length: {duration} s.
Snapshots (label @ seconds): {snapshots}

Write one field per line. In When, give the visible error interval in seconds from clip start, with one decimal. For each Where box, copy both the snapshot label and its one-decimal time from the list. Use a snapshot inside the When interval. Box the affected region in integer xyxy on a 0–1000 grid. Omit Where if no listed frame shows it. Use When: unavailable if timing is unclear. Repeat When and Where for separate occurrences, and add E2, E3 for other errors.

For a clip with a clear error, use this layout:
<evidence>
E1 What: The left wrist bends back during the lift.
When: [1.2, 2.6] s
Where:
  S2 @ 1.8 s = [110,290,182,425]
</evidence>
<answer>
Overall: fail
Feedback E1: The left wrist bends back during the lift. Keep your left wrist straight as you lift.
</answer>

For a clip with no clear error:
<evidence>
No errors.
</evidence>
<answer>
Overall: pass
Feedback: Overall execution is good.
</answer>

Output only the two blocks for this clip. On each fail Feedback E# line, briefly name the visible error, then give one concrete correction.
\end{lstlisting}
\Needspace{4\baselineskip}
\noindent\textbf{Answer-only}\par\nopagebreak
\begin{lstlisting}
Judge the exercise in the video using the technique notes. Mark fail only for a clear form error during active execution. Ignore setup, rest, and minor or ambiguous deviations. Write in English.

Exercise: {action}
Technique notes:
{notes}
Clip length: {duration} s.
Snapshots (label @ seconds): {snapshots}

Output only the answer block. In the fail Feedback line, briefly name each visible error, then give one concrete correction per error.

For a clip with a clear error:
<answer>
Overall: fail
Feedback: The left wrist bends back during the lift. Keep your left wrist straight as you lift.
</answer>

For a clip with no clear error:
<answer>
Overall: pass
Feedback: Overall execution is good.
</answer>
\end{lstlisting}

\subsection{QEVD User Messages}
\noindent\textbf{CoT}\par\nopagebreak
\begin{lstlisting}
Judge the exercise in the video using the technique notes. Mark fail only for a clear form error during active execution. Ignore setup, rest, and minor or ambiguous deviations. Write in English.

Exercise: {action}
Technique notes:
{notes}
Clip length: {duration} s.
Snapshots (label @ seconds): {snapshots}

Report up to four distinct visible errors, prioritizing the clearest. Give each error one E# and one What line. If it recurs, keep the same E# and list each separate When interval once, in chronological order. Merge overlapping or touching intervals. Write one Feedback E# per error: briefly name the error, then give one concrete correction.

Use one decimal for seconds from clip start. Under each When, list the Where boxes for that interval, copying the snapshot label and time from the list. Use integer xyxy on a 0–1000 grid. Omit Where if no listed snapshot shows the error. Use When: unavailable if timing is unclear.

For a clip with a clear error:
<evidence>
E1 What: The left wrist bends back during the lift.
When: [1.2, 2.6] s
Where:
  S2 @ 1.8 s = [110,290,182,425]
When: [4.1, 5.2] s
Where:
  S5 @ 4.6 s = [118,298,191,432]
</evidence>
<answer>
Overall: fail
Feedback E1: The left wrist bends back during the lift. Keep your left wrist straight as you lift.
</answer>

For a clip with no clear error:
<evidence>
No errors.
</evidence>
<answer>
Overall: pass
Feedback: Overall execution is good.
</answer>

Output only the two blocks for this clip.
\end{lstlisting}
\Needspace{4\baselineskip}
\noindent\textbf{Answer-only}\par\nopagebreak
\begin{lstlisting}
Judge the exercise in the video using the technique notes. Mark fail only for a clear form error during active execution. Ignore setup, rest, and minor or ambiguous deviations. Write in English.

Exercise: {action}
Technique notes:
{notes}
Clip length: {duration} s.
Snapshots (label @ seconds): {snapshots}

Output only the answer block. In the fail Feedback line, report up to four distinct visible errors, prioritizing the clearest. Name each error once even if it recurs, then give one concrete correction for that error.

For a clip with a clear error:
<answer>
Overall: fail
Feedback: The left wrist bends back during the lift. Keep your left wrist straight as you lift.
</answer>

For a clip with no clear error:
<answer>
Overall: pass
Feedback: Overall execution is good.
</answer>
\end{lstlisting}

\end{document}